\pdfoutput=1
\documentclass[11pt]{article}

\usepackage[T1]{fontenc}
\usepackage[utf8]{inputenc}
\usepackage{lmodern}
\usepackage[letterpaper,margin=1in]{geometry}
\usepackage{amsmath,amssymb,amsthm}
\usepackage{booktabs,array,tabularx}
\usepackage{enumitem}
\usepackage{microtype}
\usepackage{tikz}
\usetikzlibrary{arrows.meta,positioning}
\usepackage[colorlinks=true,linkcolor=blue!50!black,citecolor=blue!50!black,urlcolor=blue!50!black]{hyperref}

\setlist{itemsep=2pt,topsep=4pt}

\theoremstyle{plain}
\newtheorem{theorem}{Theorem}
\newtheorem{lemma}{Lemma}
\newtheorem*{lemmaprime}{Lemma 3$'$}
\newtheorem{corollary}{Corollary}
\newtheorem{proposition}{Proposition}
\theoremstyle{definition}
\newtheorem{definition}{Definition}
\newtheorem{remark}{Remark}

\newcommand{\R}{\mathbb{R}}
\newcommand{\Iv}[1]{[\,#1\,]}
\newcommand{\xs}{x^{*}}
\DeclareMathOperator{\Ker}{Ker}

\title{Exact Quotients of Evolutionary Search\\under Selection and Mutation}
\author{Dominic A. Wilson\\[2pt]
\small University of Findlay, Findlay, Ohio, USA\\
\small\texttt{dominic.wilson@findlay.edu}}
\date{December 2026}

\begin{document}
\maketitle

\begin{abstract}
\noindent An evolutionary algorithm on bit strings is a Markov process on a very large state space, but sometimes the genotypes can be grouped into blocks whose totals evolve on their own, exactly. For binary tournament selection followed by any invertible mutation operator, on a one-to-one fitness function, we prove that a partition gives such an exact reduction if and only if it is compatible with mutation and every block holds an unbroken run of fitness ranks. For bitwise mutation at rates other than $0$, $1/2$ and $1$, compatibility with mutation means equitability on the hypercube. For selection alone, the one-to-one condition is due to Rowe, Vose and Wright (2005a), and Good, Parker, Puljiz and Rowe (2016) extend it to general win probabilities, including ties. Our new step is to show that compatibility with the composition forces compatibility with each operator. With ties broken uniformly at random, the characterization for arbitrary invertible mutation extends to many-to-one fitness, with fitness-contiguity replaced by level-contiguity: a block that mixes fitness values must contain every genotype whose fitness lies between them, inclusive.

Under bitwise mutation, any exact reduction that isolates a unique optimum has at least $n + 1$ blocks, with equality exactly for sphere-block landscapes, in which the Hamming spheres about the optimum satisfy the contiguity condition. The coarsest such reduction is unique, and the same characterization holds for the generational finite-population chain whenever the population size is at least two. Sphere-block landscapes share one partition and mutation quotient. Yet among one-to-one sphere-block landscapes, exhaustive computation over all sphere orders for $n \le 8$ at mutation rates below $1/2$ finds the monotone order fastest and the reverse order slowest for both the (1+1)~EA and the tournament GA; at three bits these are the extremes over all 840 one-to-one landscape classes. By contrast, under proportional selection blocks must be fitness-constant, so the coarsest nontrivial reduction is the search-neutral partition behind earlier quotient graphs.
\end{abstract}

\section{Introduction}\label{sec:intro}

A representation fixes three things: a space of genotypes, the operators that move between them, and the map from genotypes to fitness. Together these determine how an evolutionary algorithm behaves, yet the resulting process lives on a space of size $2^n$ or larger. Exact analysis is possible only when $n$ is small, or that space can be reduced without losing information.

The simplest kind of reduction is an aggregation. The genotypes are partitioned into blocks, and the dynamics of the block totals can be written in terms of those totals alone. When this holds the partition is called compatible with the dynamics, and the reduced system is its quotient (Rowe, Vose and Wright, 2005a, 2005b). The reduction is exact: nothing is approximated, and quantities such as hitting times are preserved.

Two lines of work have used such reductions on bit strings, with different rules.
\begin{itemize}
\item \textbf{Quotient graphs.} Wilson and Kaur (2008) group fitness-neutral genotypes according to their mutation behavior. In the exact compatibility framework used in this paper, the corresponding construction is the coarsest equitable refinement of the fitness levels, and its quotient graph is an exact model of mutation between the blocks. Blocks never mix fitness values.
\item \textbf{Sphere chains.} In monotonic Hamming sphere landscapes (Wilson, 2026), every point of a nearer Hamming sphere about the unique optimum is fitter than every point of a farther one. Although every genotype has a different fitness, the (1+1)~EA and a two-member tournament GA reduce exactly to chains on distance classes. Blocks mix many fitness values.
\end{itemize}

The first rule cannot explain the second. A one-to-one landscape has only singleton search-neutral sets, so its quotient graph is the whole hypercube. This paper resolves the mismatch by asking, for a given selection scheme, which partitions of the genotypes are compatible with selection followed by mutation. Informally, the two operators impose separate requirements. Under bitwise mutation, genotypes may share a block only if they have the same number of neighbours in every block; under tournament selection, every block must hold an unbroken run of fitness ranks. A partition gives an exact quotient exactly when both hold.

The answer separates two properties of a landscape. Exact reducibility is governed by the geometry of the partition: which genotypes can be aggregated. Search difficulty can vary with the ranking imposed on that same geometry: the order in which selection prefers the aggregate states. Sphere-block landscapes make the separation concrete, since they share one geometry while, at three bits, they include both the fastest and the slowest landscapes.

\subsection*{Contributions}

\begin{itemize}
\item \textbf{A characterization (Theorem~\ref{thm:main}).} For binary tournament selection followed by any invertible mutation operator, on a one-to-one fitness function, a partition is compatible if and only if it is compatible with mutation and fitness-contiguous. For bitwise mutation at any rate other than $0$, $1/2$ and $1$, compatibility with mutation is equitability on the hypercube. The selection half is Theorem~4 of Rowe, Vose and Wright (2005a), and the mutation half is classical (Godsil, 1993). The new step is that compatibility with the composition forces compatibility with each operator; Section~\ref{sec:other} applies it to $q$-ary strings, to the complement map and, in part, to larger tournaments.
\item \textbf{Many-to-one fitness (Theorem~\ref{thm:ties}).} With ties broken uniformly at random, the same statement holds with fitness-contiguity replaced by level-contiguity: a block inside one fitness level is unrestricted, but a block that mixes fitness values must contain every genotype in its range, inclusive. The selection-only part is a case of Good, Parker, Puljiz and Rowe (2016); the combined statement is new. The search-neutral partitions of quotient graphs are therefore exact under tournament selection too.
\item \textbf{The smallest quotient (Corollary~\ref{cor:smallest}).} A compatible partition that isolates the optimum has at least $n + 1$ blocks, with equality exactly for sphere-block landscapes, and the coarsest such partition is unique (Proposition~\ref{prop:unique}). Among one-to-one landscapes, this class contains the monotonic Hamming sphere landscapes and the traps, and it is closed under reordering of the spheres.
\item \textbf{Finite populations (Corollary~\ref{cor:finite}).} For the generational tournament GA with population size $r \ge 2$, exactly the same partitions are exact. The forward direction is due to Vose (1999); the converse is proved directly and fails for $r = 1$.
\item \textbf{Geometry and ranking (Section~\ref{sec:comp}).} Which genotypes may be merged fixes the size of the exact model; the order of the blocks in the fitness ranking fixes the expected hitting time. Over all one-to-one sphere-block landscapes, computed exactly from the $n!$ sphere orders for every $n$ up to 8 and mutation rates below $1/2$, the monotone order is the fastest and the reverse order the slowest; at three bits these are also the fastest and slowest of all 840 landscape classes.
\item \textbf{One statement for two constructions (Section~\ref{sec:finite-prop}).} Under fitness-proportional selection the compatible partitions are the equitable, fitness-constant ones, and the coarsest nontrivial one is the search-neutral partition of Section~\ref{sec:qg}. Under tournament selection they are the equitable, level-contiguous ones, reducing to fitness-contiguous partitions for one-to-one fitness. The selection scheme decides how much exact reduction a representation admits.
\end{itemize}

The theorems hold for every $n$. The computations check them, and the code, exhaustively at $n = 3$, where all 840 symmetry classes of one-to-one landscapes, all 11,991 classes with ties and all 4,140 partitions of the eight genotypes can be enumerated.

\section{Background and related work}\label{sec:background}

\subsection{Coarse graining of genetic algorithms}\label{sec:coarse}

Rowe, Vose and Wright (2005a) define a coarse graining by a commutative diagram and give a differential criterion for it. They apply the criterion to the infinite-population model of the simple genetic algorithm. Two of their results are the foundation of this paper.
\begin{itemize}
\item For proportional selection with mutation and no crossover, the stochastic model is compatible with a partition exactly when fitness is constant on blocks and mutation is compatible, apart from a degenerate case (their Theorem~2).
\item For binary tournament selection on a one-to-one fitness function, selection is compatible with a partition exactly when the partition is fitness-contiguous (their Theorem~4). They remark that tournament selection with mutation can be made compatible by choosing a mutation operator to suit the partition.
\end{itemize}

Their companion paper (2005b) treats linear systems. It shows that the permutations commuting with bitwise mutation are exactly the automorphisms of the hypercube, and that orbits of any subgroup of those automorphisms are compatible with mutation. Unitation classes are given as an example. The same paper notes that unitation classes are not compatible with crossover.

Good, Parker, Puljiz and Rowe (2016) extend the tournament result to selection maps with arbitrary win probabilities, where contiguity is defined relative to the map. Their Theorem~3.2 covers binary tournaments in which ties are broken with probability $1/2$, so it contains the selection-only part of our tie extension (Lemma~3$'$). They prove that aggregations of the infinite-population model carry over to families of finite-population Markov chains. They also show that deciding whether a Markov chain has any nontrivial aggregation is NP-complete. Our computations do not conflict with that result, because we refine a given starting partition, which is a polynomial task.

Markov chain models of finite-population genetic algorithms go back to Nix and Vose (1992). Their state space grows quickly with population size and string length, and lumping in the sense of Kemeny and Snell (1960), called ordinary lumpability by Buchholz (1994), is the classical way to shrink it. Spears and De~Jong (1997) give an algorithm that merges states of the exact transition matrix, and Moey and Rowe (2004) study how to obtain such reduced models for OneMax under selection and mutation without first building the full matrix. Both approaches are numerical: they find a lumping for one instance rather than characterizing which instances have one.

Mitavskiy, Rowe, Wright and Schmitt (2008) define a quotient of a Markov chain for an arbitrary equivalence relation. Its transition probabilities are weighted by the stationary distribution of the original chain, so it preserves stationary behaviour but not, in general, the transient dynamics; they use it to study how the stationary distribution concentrates on homogeneous populations as the mutation rate decreases. Hitting times are transient quantities, so this paper needs exact lumpability in the ordinary sense instead. In the infinite-population setting, Stephens and Waelbroeck (1999) coarse-grain the evolution equations by schemata to study recombination, and Rowe, Vose and Wright (2002, 2010) describe the operators that respect a group action on the search space, whose orbits then give compatible partitions.

None of these papers asks, for a fixed mutation operator, which fitness landscapes admit small exact quotients under the combined selection-mutation dynamics. That is the question here; for bitwise mutation it becomes a combinatorial condition on the hypercube.

\subsection{Equitable partitions and quotient graphs}\label{sec:eqpart}

A partition of the vertices of a graph is equitable when every vertex of a block has the same number of neighbours in each block (Godsil, 1993). Equitable partitions were connected to fitness landscapes by Stadler and Tinhofer (1999) and to aggregation of variables by Shpak, Stadler, Wagner and Hermisson (2004). Equitable partitions of the hypercube are also studied as perfect colorings (Fon-Der-Flaass, 2007), and symmetry reductions of reversible Markov chains rest on the same invariant-subspace property (Boyd, Diaconis, Parrilo and Xiao, 2005).

Neutrality, the presence of neighbouring genotypes of equal fitness, is a structural property of fitness landscapes that shapes evolutionary dynamics (Reidys and Stadler, 2001). Wilson and Kaur (2008, 2009) use quotient graphs to model neutrality in evolutionary search. Their construction groups fitness-neutral genotypes according to their mutation behavior and represents transitions between the resulting classes by a quotient graph. In the formulation used here, the corresponding exact construction is the coarsest equitable partition that refines the partition into fitness levels.

Section~\ref{sec:qg} shows that under proportional selection this partition is the coarsest exact reduction with more than one block, and Remark~\ref{rem:earlier} compares it with the original definition based on phenotypic search distributions.

\subsection{Rank invariance and symmetry}\label{sec:rank}

Algorithms that only compare fitness values behave identically on landscapes with the same ranking. Two landscapes lie in the same symmetry class when one is obtained from the other by an automorphism of the hypercube, that is, a translation followed by a permutation of the bit positions (Section~\ref{sec:count}). Liefooghe and Verel (2026) combine rank invariance with the automorphisms of the hypercube and enumerate all landscape classes for $n$ up to 3. They count 840 classes of one-to-one landscapes at $n = 3$, the number used here, and study hill climbers on them. Their inventory is a classification of landscapes. It does not address aggregation of the dynamics.

Two notions from black-box complexity explain why symmetry classes are the right unit. Unbiased algorithms (Lehre and Witt, 2012) use variation operators that are invariant under every automorphism of the hypercube, so they perform identically on all landscapes in a symmetry class. Bitwise mutation and uniform crossover are unbiased; one-point crossover is not, because it depends on the order of the bit positions. Ranking-based algorithms (Doerr and Winzen, 2014) use only the relative order of fitness values, as tournament selection and the (1+1)~EA do. For these algorithms the 840 classes of Section~\ref{sec:comp} are exact. Proportional selection is not ranking-based, so its results in Section~\ref{sec:comp} depend on the fitness values chosen.

\subsection{Landscapes ordered by distance}\label{sec:distance}

OneMax and its translates are the standard easy case, and traps the standard deceptive case; both are functions of the distance to the optimum. Monotonic Hamming sphere landscapes (Wilson, 2026) are the one-to-one landscapes that respect the same order: every point of a nearer sphere is fitter than every point of a farther one. That paper proves that the distance process of the (1+1)~EA on such a landscape is the OneMax chain, and gives analogous reductions for a two-member tournament GA. Corollary~\ref{cor:smallest} below shows that these reductions are the smallest instance of a general rule and identifies the full class of landscapes that share them.

\subsection{Runtime analysis and partitions of the search space}\label{sec:runtime}

Runtime analysis also partitions the search space, but to bound hitting times rather than to reduce the chain exactly. The fitness-level method (Wegener, 2002) splits the search space into levels ordered by fitness and bounds the expected optimization time of an elitist algorithm by the probabilities of leaving each level. Sudholt (2013) and Doerr and K\"otzing (2024) give lower-bound versions that add conditions on the transitions between levels. Fitness levels are fitness-contiguous by construction. For the tournament GA, Theorem~\ref{thm:main} says when a level partition is also an exact reduction: precisely when it is equitable. When it is not, fitness levels support bounds but not an exact reduced model.

Distance to the optimum plays the same role for OneMax, on which the (1+1)~EA reduces exactly to a chain on Hamming distance. Exact hitting times for that chain go back to Garnier, Kallel and Schoenauer (1999), and Chicano, Sutton, Whitley and Alba (2015) give closed forms for the fitness distribution after bit-flip mutation using Krawtchouk polynomials. Doerr, Johannsen and Winzen (2012) show that the (1+1)~EA needs at least $(1 - o(1))\, e n \ln n$ expected iterations on every function with a unique optimum, the OneMax value. He, Chen and Yao (2015) characterize the easiest and hardest functions for an elitist (1+1)~EA within a class sharing its optima: the easiest are unimodal and the hardest deceptive. Section~\ref{sec:geometry} finds both extremes, for the EA and for the tournament GA at $n = 3$, inside the sphere-block family, whose members share one partition and mutation quotient.

This paper proves no runtime bounds. Its relation to runtime analysis is to say when the reduced chains such analyses use are exact, and for which landscapes besides OneMax.

\section{Preliminaries}\label{sec:prelim}

\subsection{Search space, fitness and populations}\label{sec:space}

The search space is $\Omega = \{0,1\}^n$ with $N = 2^n$ points, Hamming distance $d$, and hypercube adjacency matrix $A$. The fitness function $f$ on $\Omega$ is maximized (without loss of generality), and $\xs$ denotes an optimum. Where $f$ is assumed one-to-one, this is stated: in Sections~\ref{sec:tournament} to~\ref{sec:main} and in Theorem~\ref{thm:main}. Indicator brackets are used throughout: $\Iv{P}$ is $1$ when $P$ holds and $0$ otherwise.

A population is a vector $q$ in the simplex $\Lambda$ of nonnegative vectors in $\R^N$ that sum to $1$; $q_i$ is the proportion of genotype $i$. The standard basis vector for genotype $i$ is $e_i$.

\subsection{Mutation}\label{sec:mutation}

Bitwise mutation flips each bit independently with probability $p$. Its matrix is symmetric:
\begin{equation*}
M_{x,y} = p^{\,d(x,y)}\,(1-p)^{\,n-d(x,y)} .
\end{equation*}
$A$ and $M$ are diagonalized by the Walsh functions (Godsil, 1993; Vose, 1999). This follows directly from writing both as tensor expressions in $2 \times 2$ matrices:
\begin{equation*}
M = \bigotimes_{i=1}^{n} \begin{pmatrix} 1-p & p \\ p & 1-p \end{pmatrix}, \qquad A = \sum_{i=1}^{n} I^{\otimes (i-1)} \otimes \begin{pmatrix} 0 & 1 \\ 1 & 0 \end{pmatrix} \otimes I^{\otimes (n-i)} .
\end{equation*}
Every factor is diagonalized by the $2 \times 2$ Hadamard matrix, so $A$ and $M$ are both diagonalized by its $n$-fold tensor product, whose columns are the Walsh functions. Let $V_k$ be the span of the Walsh functions of order $k$, for $k = 0, \dots, n$. Then
\begin{equation*}
A\,w = (n-2k)\,w, \qquad M\,w = (1-2p)^{k}\,w \qquad \text{for } w \in V_k .
\end{equation*}

\subsection{Binary tournament selection}\label{sec:tournament}

Until Section~\ref{sec:ties}, $f$ is one-to-one, so the fitter of two genotypes is well defined. In the infinite-population model (Rowe, Vose and Wright, 2005a, Section~5), two members are drawn independently from $q$ and the fitter one is kept:
\begin{equation*}
T(q)_i = q_i^2 + 2\,q_i \sum_{j} q_j\,\Iv{f_j < f_i} .
\end{equation*}
$T$ is quadratic. Write $T(q) = B(q,q)$ with the symmetric bilinear map
\begin{equation*}
B(x,v)_i = x_i v_i + x_i \sum_j v_j\,\Iv{f_j < f_i} + v_i \sum_j x_j\,\Iv{f_j < f_i} .
\end{equation*}
For a basis vector this simplifies, because $f$ is one-to-one, to
\begin{equation}\label{eq:Bbasis}
B(e_h, v)_i = v_i\,\Iv{f_h < f_i} + \Iv{h = i} \sum_{l} v_l\,\Iv{f_l \le f_h} .
\end{equation}
One generation is selection followed by mutation: $G = M \circ T$.

\subsection{Partitions and compatibility}\label{sec:compat}

Let $\pi$ be a partition of $\Omega$ into $k$ blocks, written $i \equiv j$ when $i$ and $j$ share a block. Its matrix $\Xi$ has a row per block and a column per genotype, with entry $1$ when the genotype lies in the block. $\Xi q$ is the vector of block totals. The kernel $K = \Ker \Xi$ consists of the vectors that sum to zero on every block, that is, the ways of moving population mass within blocks without changing any block total; it is spanned by the differences $e_i - e_j$ with $i \equiv j$. For partitions $\pi$ and $\pi'$, write $\pi \preceq \pi'$ ($\pi$ refines $\pi'$) when every block of $\pi$ lies in a block of $\pi'$, and write $K_\pi$ for the kernel of the matrix of $\pi$. The discrete partition is the one in which every genotype forms a block of its own.

\begin{definition}[compatible; Rowe, Vose and Wright, 2005a]
A map $H$ from $\Lambda$ to $\Lambda$ is compatible with $\pi$ when $\Xi q = \Xi q'$ implies $\Xi H(q) = \Xi H(q')$. In other words, the next block totals depend only on the current block totals, not on how mass is spread within the blocks. Then a quotient map on block totals exists and reproduces the dynamics exactly.
\end{definition}

\begin{definition}[equitable; Godsil, 1993]
$\pi$ is equitable when any two genotypes of the same block have the same number of hypercube neighbours in every block.
\end{definition}

\begin{definition}[fitness-contiguous; Rowe, Vose and Wright, 2005a]\label{def:fc}
$\pi$ is fitness-contiguous when every block is an unbroken run in the fitness ranking: if $i \equiv j$ and $f_i < f_l < f_j$, then $l \equiv i$.
\end{definition}

\subsection{A worked example on three bits}\label{sec:example}

Take $n = 3$, the standard binary coding of 0 to 7 with fitness equal to the decoded value, and $p = 0.1$. The optimum is $\xs = 111$, and the ranking from best to worst is $111, 110, 101, 100, 011, 010, 001, 000$. Three partitions show what each condition of Theorem~\ref{thm:main} does, and that neither condition implies the other.

\emph{Equitable but not fitness-contiguous.} Take the sphere partition $\{111\}$, $S_1 = \{110, 101, 011\}$, $S_2 = \{100, 010, 001\}$, $\{000\}$. A partition into Hamming spheres about a point is always equitable: a member of $S_j$ has $j$ neighbours in $S_{j-1}$ and $3 - j$ in $S_{j+1}$. But $S_1$ holds the fitness values 6, 5 and 3, while $100$, with fitness 4, lies in $S_2$, so $S_1$ is not a run of ranks. Consider the populations $q = (e_{110} + e_{100})/2$ and $q' = (e_{011} + e_{100})/2$. Both have half their mass in $S_1$ and half in $S_2$. In $q$ the tournament favours $110$ over $100$; in $q'$ it favours $100$ over $011$. After selection the totals on $(S_1, S_2)$ are therefore $(3/4, 1/4)$ and $(1/4, 3/4)$, and after mutation the totals on $(\{111\}, S_1, S_2, \{000\})$ are $(0.063, 0.601, 0.309, 0.027)$ and $(0.027, 0.309, 0.601, 0.063)$. The block totals of the current population do not determine those of the next, so the sphere partition is not compatible.

\emph{Fitness-contiguous but not equitable.} Take the partition into consecutive pairs of ranks: $\{111\}$, $\{110, 101\}$, $\{100, 011\}$, $\{010, 001\}$, $\{000\}$. Every block is a run of ranks, but in the block $\{100, 011\}$ only $011$ is adjacent to $111$. The populations $e_{100}$ and $e_{011}$ have the same block totals, and selection leaves a population of one genotype unchanged. Mutation then moves mass $p^2 (1 - p) = 0.009$ from $e_{100}$ into $\{111\}$, but $p (1 - p)^2 = 0.081$ from $e_{011}$, so this partition is not compatible either.

\emph{Both.} Take $\{111\}$, $\{110, 101\}$, $\{100\}$, $\{011\}$, $\{010, 001\}$, $\{000\}$. Each block is a run of ranks, and the partition is equitable; Figure~\ref{fig:binary} in Section~\ref{sec:notsb} shows its neighbour counts. Theorem~\ref{thm:main} says it is compatible. It is the coarsest compatible partition isolating $\xs$ for this landscape (Section~\ref{sec:notsb}).

\section{Main theorem}\label{sec:main}

\begin{theorem}\label{thm:main}
Let $f$ be one-to-one.
\begin{enumerate}[label=(\alph*)]
\item For any invertible mutation matrix $M$, a partition $\pi$ of $\{0,1\}^n$ is compatible with $G = M \circ T$ if and only if $MK \subseteq K$ and $\pi$ is fitness-contiguous.
\item For bitwise mutation with $0 < p < 1$ and $p \ne 1/2$, $\pi$ is compatible with $G$ if and only if $\pi$ is equitable and fitness-contiguous.
\end{enumerate}
\end{theorem}

The proof uses three lemmas. The third is a known result.

\begin{lemma}[criterion]\label{lem:criterion}
$\pi$ is compatible with $G$ if and only if
\begin{equation}\label{eq:criterion}
\Xi\,M\,B(x,v) = 0 \qquad \text{for all } x \in \R^N \text{ and all } v \in K .
\end{equation}
\end{lemma}

\begin{proof}
Suppose \eqref{eq:criterion} holds and $\Xi q = \Xi q'$. Put $v = q' - q$, which lies in $K$. Since $B$ is symmetric and bilinear, $G(q') - G(q) = M\big(2B(q,v) + B(v,v)\big)$, and $\Xi$ annihilates both terms.

Conversely, suppose $\pi$ is compatible. Take $q$ in the relative interior of $\Lambda$ and $v$ in $K$. Every vector of $K$ sums to zero, so $q + tv$ lies in $\Lambda$ for all small $t$, and $\Xi(q + tv) = \Xi q$. Compatibility gives $\Xi M\big(2tB(q,v) + t^2 B(v,v)\big) = 0$ for all small $t$, hence $\Xi M B(q,v) = 0$. The interior of $\Lambda$ spans $\R^N$ and $B$ is linear in its first argument, so \eqref{eq:criterion} holds for every $x$.
\end{proof}

In words, a change $v$ in $K$ moves mass within blocks and is invisible to the block totals; condition~\eqref{eq:criterion} asks that its effect after selection and mutation be invisible too. This is the differential criterion of Rowe, Vose and Wright (2005a, Theorem~1), specialized to a quadratic map.

\begin{lemma}[mutation]\label{lem:mutation}
Let $0 < p < 1$ with $p \ne 1/2$. Then $MK \subseteq K$ if and only if $AK \subseteq K$, if and only if $\pi$ is equitable.
\end{lemma}

\begin{proof}
The entry of $\Xi A$ in row $b$ and column $i$ is the number of neighbours of $i$ in block $b$. So $\Xi A(e_i - e_j) = 0$ for all $i \equiv j$ exactly when $\pi$ is equitable, and these differences span $K$. This gives the second equivalence. It is the classical description of equitable partitions (Godsil, 1993): the indicator vectors of the blocks span an $A$-invariant subspace, and since $A$ is symmetric, its orthogonal complement $K$ is $A$-invariant too.

For the first, let $E_k$ be the orthogonal projection onto $V_k$. Then $A = \sum_k (n - 2k)E_k$ and $M = \sum_k (1 - 2p)^k E_k$. The eigenvalues $n - 2k$ are distinct. Let $a = 1 - 2p$. For $0 < p < 1$ and $p \ne 1/2$ we have $0 < |a| < 1$, so the eigenvalues $a^k$ are distinct: if $a^k = a^l$ with $k < l$, then $a^{l-k} = 1$, which is impossible. By Lagrange interpolation each $E_k$ is a polynomial in $A$ and also a polynomial in $M$. Hence $A$ and $M$ are polynomials in each other and have the same invariant subspaces. So bitwise mutation preserves $K$ exactly when adjacency does, which by the first paragraph is equitability.
\end{proof}

\begin{lemma}[selection; Rowe, Vose and Wright, 2005a, Theorem~4]\label{lem:selection}
$B(x,v)$ lies in $K$ for all $x$ and all $v$ in $K$ if and only if $\pi$ is fitness-contiguous.
\end{lemma}

The proof separates the two operators. The least fit genotype $m$ loses every tournament against another genotype, so at the population $e_m$ selection passes any change $v$ through unchanged: $B(e_m, v) = v$. Condition~\eqref{eq:criterion} then involves mutation alone and forces $MK \subseteq K$ (Step~1). Because $M$ is invertible, it can then be removed from \eqref{eq:criterion}, which leaves the condition for selection alone (Step~2).

\begin{proof}[Proof of Theorem~\ref{thm:main}]
Suppose $\pi$ is compatible with $G$, so \eqref{eq:criterion} holds.

\emph{Step 1.} Let $m$ be the least fit genotype and take $x = e_m$ in \eqref{eq:Bbasis}. Then $\Iv{f_m < f_i} = 1$ for every $i \ne m$, and at $i = m$ the sum reduces to $v_m$. Hence $B(e_m, v) = v$ for every $v$. Condition~\eqref{eq:criterion} becomes $\Xi M v = 0$ for all $v$ in $K$, that is, $MK \subseteq K$. For bitwise mutation, $\pi$ is then equitable by Lemma~\ref{lem:mutation}.

\emph{Step 2.} $M$ is invertible; for bitwise mutation its eigenvalues $(1 - 2p)^k$ are nonzero. An invertible map that sends the finite-dimensional space $K$ into itself sends it onto itself, so $M^{-1}K = K$. Condition~\eqref{eq:criterion} says $MB(x,v)$ lies in $K$, hence $B(x,v)$ lies in $K$. By Lemma~\ref{lem:selection}, $\pi$ is fitness-contiguous.

\emph{Converse.} If $\pi$ is fitness-contiguous then $B(x,v)$ lies in $K$ by Lemma~\ref{lem:selection}. If $MK \subseteq K$, which for bitwise mutation means that $\pi$ is equitable (Lemma~\ref{lem:mutation}), then $MB(x,v)$ lies in $K$, which is \eqref{eq:criterion}.
\end{proof}

\begin{remark}[excluded rates]\label{rem:rates}
At $p = 1/2$ every offspring is uniform on $\Omega$, $M$ has rank one, and every partition is compatible. At $p = 0$ there is no mutation and the condition is contiguity alone. At $p = 1$ mutation is the complement map. It is invertible, so Theorem~\ref{thm:main}(a) applies, and Section~\ref{sec:other} identifies the compatible partitions.
\end{remark}

\begin{remark}[order of operators]\label{rem:order}
The same result holds for mutation followed by selection. Compatibility of $T \circ M$ is the condition $\Xi B(Mx, Mv) = 0$ for all $x$ and all $v$ in $K$. Since $M$ is invertible, $Mx$ ranges over $\R^N$. Taking $Mx = e_m$ gives $\Xi M v = 0$, so $MK = K$, and then $\Xi B(y, w) = 0$ for all $y$ and all $w$ in $K$. The converse is as before. We checked this variant numerically on all 840 classes and all 4,140 partitions at $p = 0.1$, $0.3$ and $0.7$: its compatible partitions are exactly those of $M \circ T$ in every case.
\end{remark}

\begin{remark}[what is new]\label{rem:new}
Rowe, Vose and Wright (2005a) prove Lemma~\ref{lem:selection} and note that mutation can be chosen to suit a contiguous partition. Lemma~\ref{lem:mutation} is essentially classical: equitable partitions are those whose block indicator vectors span an $A$-invariant subspace (Godsil, 1993), and the same invariant-subspace property underlies symmetry reductions of random walks on graphs (Boyd, Diaconis, Parrilo and Xiao, 2005). What is new is Step~1: compatibility with the composition forces compatibility with mutation, and invertibility of $M$ then forces compatibility with selection. So the composition has no compatible partitions beyond those compatible with both operators, for any invertible $M$ (Theorem~\ref{thm:main}(a)); for bitwise mutation these are the equitable, fitness-contiguous partitions.
\end{remark}

\subsection{Many-to-one fitness}\label{sec:ties}

Neutrality needs ties. Let $f$ be any fitness function, and let the binary tournament break a tie uniformly at random. Write $W_{ij} = 2$ if $f_j < f_i$, $W_{ij} = 1$ if $f_j = f_i$, and $W_{ij} = 0$ if $f_j > f_i$. Then $T(q)_i = q_i (Wq)_i$, the symmetric bilinear map is $B(x, v) = (x \circ Wv + v \circ Wx)/2$, where $\circ$ is the entrywise product, and $W_{ij} + W_{ji} = 2$ for all $i$ and $j$. For one-to-one $f$ this is the map of Section~\ref{sec:tournament}.

\begin{definition}[level-contiguous]\label{def:lc}
$\pi$ is level-contiguous when every block that contains genotypes of two different fitness values also contains every genotype whose fitness lies between those values, inclusive. For example, if the fitness values are 0, 1 and 2, a block may hold only some of the genotypes of fitness 1; but a block that holds a genotype of fitness 0 and one of fitness 2 must hold every genotype of fitness 0, 1 and 2. A block inside one fitness level is unrestricted. For one-to-one $f$ this is Definition~\ref{def:fc}.
\end{definition}

\begin{lemmaprime}[selection with ties; Good, Parker, Puljiz and Rowe, 2016, Theorem~3.2]
$B(x, v)$ lies in $K$ for all $x$ and all $v$ in $K$, that is, $T$ is compatible with $\pi$, if and only if $\pi$ is level-contiguous.
\end{lemmaprime}

\begin{proof}
By the criterion of Lemma~\ref{lem:criterion} with $M$ replaced by the identity, $T$ is compatible exactly when $\Xi B(x, v) = 0$ for all $x$ and all $v$ in $K$. Take $v = e_a - e_b$ with $a \equiv b$ in block $\beta$. These differences span $K$. The computation below shows that $\Xi B(x, v) = 0$ for all $x$ exactly when every genotype outside $\beta$ compares the same way with $a$ and with $b$. Then
\begin{equation*}
2B(x, v) = x \circ (W_{\cdot a} - W_{\cdot b}) + e_a (Wx)_a - e_b (Wx)_b ,
\end{equation*}
where $W_{\cdot a}$ denotes column $a$ of $W$. The total of this vector on a block $c \ne \beta$ is $\sum_{i \in c} x_i (W_{ia} - W_{ib})$, which vanishes for all $x$ exactly when $W_{ia} = W_{ib}$ for every $i$ in $c$. On $\beta$ itself, using $W_{ai} = 2 - W_{ia}$, the terms with $i$ in $\beta$ cancel, and the total is $\sum_{i \notin \beta} x_i (W_{ib} - W_{ia})$, which vanishes under the same condition. So $T$ is compatible exactly when every genotype outside the block of $a$ and $b$ compares the same way with $a$ and with $b$. If $f_a = f_b$ this always holds. If $f_a < f_b$ it fails exactly for a genotype $i$ outside the block with $f_a \le f_i \le f_b$.
\end{proof}

For one-to-one $f$, level-contiguity is fitness-contiguity, so this proof also proves Lemma~\ref{lem:selection}, and the paper does not rely on Rowe, Vose and Wright (2005a, Theorem~4). Lemma~3$'$ is the case of uniform tie breaking of the general win-probability result of Good, Parker, Puljiz and Rowe (2016, Theorem~3.2); the proof above is direct and gives the condition in the explicit form of Definition~\ref{def:lc}.

\begin{theorem}\label{thm:ties}
Let $f$ be any fitness function, let ties be broken uniformly at random, and let $0 < p < 1$ with $p \ne 1/2$. A partition is compatible with $G = M \circ T$ if and only if it is equitable and level-contiguous. More generally, for any invertible mutation matrix $M$, $G = M \circ T$ is compatible with $\pi$ if and only if $MK \subseteq K$ and $\pi$ is level-contiguous.
\end{theorem}

\begin{proof}
Lemma~\ref{lem:criterion} holds unchanged, since $T$ is still quadratic. The key step replaces Step~1 of Theorem~\ref{thm:main}. Let $a \equiv b$ with $f_a \le f_b$ and $v = e_a - e_b$. By definition $2B(e_a, v) = e_a (Wv)_a + v \circ W_{\cdot a}$, and here $(Wv)_a = 1 - W_{ab}$ and $v \circ W_{\cdot a} = e_a - W_{ba} e_b$. If $f_a < f_b$, then $W_{ab} = 0$ and $W_{ba} = 2$, so $B(e_a, v) = v$. If $f_a = f_b$, then $W_{ab} = W_{ba} = 1$, so $B(e_a, v) = v/2$. Either way condition~\eqref{eq:criterion} at $x = e_a$ gives $\Xi M v = 0$. These differences span $K$, so $MK \subseteq K$, which for bitwise mutation means that $\pi$ is equitable (Lemma~\ref{lem:mutation}). Step~2 and the converse are then as in Theorem~\ref{thm:main}, with Lemma~3$'$ in place of Lemma~\ref{lem:selection}.
\end{proof}

Three consequences matter for neutrality. First, every equitable partition whose blocks lie inside fitness levels is compatible; in particular the search-neutral partition $\sigma$ of Section~\ref{sec:qg} gives an exact model under tournament selection as well as under proportional selection. Second, tournament selection also admits equitable blocks that merge whole consecutive fitness levels, which proportional selection forbids, so under tournament selection $\sigma$ need not be the coarsest compatible partition (Section~\ref{sec:n3} gives an example). Third, Proposition~\ref{prop:unique} and Corollary~\ref{cor:smallest} in Section~\ref{sec:smallest} also cover landscapes with ties and a unique optimum: the coarsest compatible partition isolating $\xs$ is unique, and it has at least $n + 1$ blocks, with equality exactly for sphere-block landscapes. OneMax, traps and the needle are sphere-block, which matches the 7-state pair chains computed for them at $n = 3$.

\subsection{Other mutation and selection operators}\label{sec:other}

Bitwise mutation enters the proofs of Theorems~\ref{thm:main} and~\ref{thm:ties} only through Lemma~\ref{lem:mutation}. Part~(a) of Theorem~\ref{thm:main}, and the general form of Theorem~\ref{thm:ties}, need nothing but an invertible mutation matrix, so the characterization carries over to any mutation operator whose invariant subspaces are known. Three cases follow.

\emph{$q$-ary strings.} On strings of length $n$ over an alphabet of $q \ge 3$ letters, uniform mutation replaces each letter with probability $p$ by one of the other $q - 1$ letters, chosen uniformly. Its matrix is the tensor product of $n$ copies of $(1 - p)I + p(J - I)/(q - 1)$, where $J$ is the all-ones matrix. It has the same eigenspaces as the adjacency matrix of the Hamming graph $H(n, q)$, with eigenvalues $\big(1 - pq/(q - 1)\big)^k$ for $k = 0, \dots, n$, against $(q - 1)n - qk$ for the adjacency matrix. For $0 < p < 1$ and $p \ne (q - 1)/q$, the number $a = 1 - pq/(q - 1)$ satisfies $0 < |a| < 1$, so the powers $a^k$ are nonzero and distinct, so the argument of Lemma~\ref{lem:mutation} shows that $MK \subseteq K$ exactly when $\pi$ is equitable on $H(n, q)$. Theorems~\ref{thm:main} and~\ref{thm:ties} therefore hold on $H(n, q)$, with equitability on that graph. At $p = (q - 1)/q$ every offspring is uniform, as at $p = 1/2$ for bits.

\emph{The complement map.} At $p = 1$, bitwise mutation complements every bit, so $M$ is the permutation that maps each string to its complement. It is invertible, and $MK \subseteq K$ exactly when complementation maps every block onto a block. By Theorem~\ref{thm:main}(a), a partition is then compatible with $G$ exactly when complementation permutes its blocks and it is fitness-contiguous (level-contiguous with ties). This is the case $p = 1$ of Remark~\ref{rem:rates}. Section~\ref{sec:n3} checks this case, and Theorem~\ref{thm:main}(a) for two other kinds of invertible $M$, on all partitions of 120 three-bit landscape classes.

\emph{Larger tournaments.} For one-to-one $f$ and $k$-tournament selection, $T_k(q)_i = F_{\le}(i)^k - F_{<}(i)^k$, where $F_{\le}(i)$ and $F_{<}(i)$ are the total proportions of genotypes with fitness at most, and less than, $f_i$. At $q = e_m$, with $m$ the least fit genotype, $F_{\le}(i) = 1$ for every $i$ and $F_{<}(i) = \Iv{i \ne m}$, so the derivative of $T_k$ in any direction $v$ is $kv$. $T_k$ is not quadratic, so Lemma~\ref{lem:criterion} does not apply as stated, but its converse argument does: compatibility forces $\Xi M\, dT_k(q)\, v = 0$ for every $q$ in the relative interior of $\Lambda$ and, by continuity, at $q = e_m$. So Step~1 goes through, and compatibility with $M \circ T_k$ forces $MK \subseteq K$ for every $k$. A full characterization still needs the selection-only result for $k > 2$, which we leave open (Section~\ref{sec:open}).

\section{The smallest quotient: sphere-block landscapes}\label{sec:smallest}

To follow the search for the optimum, a reduction must keep $\xs$ apart from everything else. We therefore ask for the coarsest compatible partition in which $\{\xs\}$ is a block.

Let $S_j$ be the Hamming sphere of radius $j$ about $\xs$, for $j = 0, \dots, n$. The spheres form the sphere partition, with $n + 1$ blocks.

\begin{definition}[sphere-block]\label{def:sb}
A landscape with a unique optimum $\xs$ is sphere-block when the sphere partition is level-contiguous (Definition~\ref{def:lc}): each sphere $S_j$ either lies inside one fitness level or contains every genotype whose fitness lies between its lowest and highest values. For one-to-one $f$ this says that every sphere holds an unbroken run of fitness ranks; equivalently, there is an ordering of the spheres such that every point of an earlier sphere is fitter than every point of a later one. $S_0$ comes first because $\xs$ is the optimum; the other $n$ spheres may come in any order.
\end{definition}

Among one-to-one sphere-block landscapes, monotonic Hamming sphere landscapes have the order $S_0, S_1, \dots, S_n$. One-to-one traps have the order $S_0, S_n, S_{n-1}, \dots, S_1$.

\begin{lemma}\label{lem:spheres}
If $\pi$ is equitable and $\{\xs\}$ is a block of $\pi$, then $\pi$ refines the sphere partition. The sphere partition is itself equitable.
\end{lemma}

Intuitively, equitability makes the genotypes of a block look alike from every block, including $\{\xs\}$, so they all lie at the same distance from $\xs$. The proof makes this precise by counting walks.

\begin{proof}
Equitability means $\Xi A = Q\Xi$ for a $k \times k$ matrix $Q$, hence $\Xi A^l = Q^l \Xi$ for every $l$. Read the row of the block $\{\xs\}$: on the left it is row $\xs$ of $A^l$, whose entry at $i$ is the number of walks of length $l$ from $\xs$ to $i$. On the right it is a combination of rows of $\Xi$, which is constant on blocks. So the number of walks of each length from $\xs$ is constant on blocks. The distance $d(\xs, i)$ is the least $l$ with at least one walk, so it is constant on blocks.

For the second claim, a point of $S_j$ has $j$ neighbours in $S_{j-1}$ and $n - j$ in $S_{j+1}$.
\end{proof}

\begin{corollary}[smallest quotient]\label{cor:smallest}
Let $0 < p < 1$ with $p \ne 1/2$, and let $f$ have a unique optimum $\xs$, with ties broken uniformly at random when $f$ is not one-to-one. Every partition that is compatible with $G$ and has $\{\xs\}$ as a block has at least $n + 1$ blocks. There is one with exactly $n + 1$ blocks if and only if $f$ is sphere-block, and it is then the sphere partition.
\end{corollary}

\begin{proof}
By Theorem~\ref{thm:main}, or by Theorem~\ref{thm:ties} with ties, the partition is equitable, so by Lemma~\ref{lem:spheres} it refines the sphere partition and has at least $n + 1$ blocks. With exactly $n + 1$ it equals the sphere partition, which must then be level-contiguous (fitness-contiguous for one-to-one $f$); that is Definition~\ref{def:sb}. Conversely, for a sphere-block landscape the sphere partition is equitable and level-contiguous, hence compatible.
\end{proof}

\begin{proposition}[unique coarsest quotient isolating the optimum]\label{prop:unique}
Under the hypotheses of Theorem~\ref{thm:main}(b), or of Theorem~\ref{thm:ties} with a unique optimum $\xs$, the compatible partitions in which $\{\xs\}$ is a block are closed under joins. Hence there is a unique coarsest compatible partition isolating $\xs$.
\end{proposition}

\begin{proof}
Let $\pi$ and $\pi'$ be compatible partitions with $\{\xs\}$ as a block. By Theorem~\ref{thm:main} both are equitable and fitness-contiguous (with ties, by Theorem~\ref{thm:ties}, equitable and level-contiguous); we show that $\pi \vee \pi'$ is too. Call the blocks of $\pi$ and $\pi'$ constituent blocks and the blocks of $\pi \vee \pi'$ join blocks.

\emph{Equitable.} Two genotypes share a join block exactly when a chain of genotypes links them in which consecutive members share a constituent block, so $K_{\pi\vee\pi'} = K_\pi + K_{\pi'}$ (summing the differences $e_i - e_j$ along such a chain gives $\subseteq$, and $\supseteq$ holds because $\pi$ and $\pi'$ both refine the join). $A$ maps this sum into itself, and Lemma~\ref{lem:mutation} applies.

\emph{Fitness-contiguous.} A join block is a union of constituent blocks connected through shared genotypes. Each constituent block is a run of ranks, and two runs that share an element form a run, so the union is a run.

\emph{With ties.} A join block that lies in one fitness level is unrestricted, so suppose it mixes values. Follow a chain from one of its single-level constituent blocks to a genotype of another level. The first constituent block on the chain that leaves the level mixes values, and it contains that whole level, because a mixing block contains every genotype whose fitness lies in its range. So every single-level constituent block lies inside a mixing constituent block, and the join block is a union of mixing constituent blocks linked through shared genotypes. Linked blocks have overlapping fitness ranges, so the union of their ranges is an interval, every genotype with fitness in it lies in one of them, and the join block is level-contiguous.

\emph{Isolating.} $\xs$ is alone in its block of both $\pi$ and $\pi'$, so no chain leaves it, and $\{\xs\}$ is a join block. The family is finite and contains the discrete partition, so the join of all its members is compatible, isolates $\xs$, and is coarser than every other member.
\end{proof}

At $n = 3$ this agrees with the enumeration of Section~\ref{sec:comp}: in each of the 840 classes, the compatible partitions isolating $\xs$ are closed under joins, and the coarsest one is unique.

\subsection{The quotient of a sphere-block landscape}\label{sec:sbquotient}

In Sections~\ref{sec:sbquotient} to~\ref{sec:notsb}, $f$ is one-to-one; the tie case of Corollary~\ref{cor:smallest} is checked in Section~\ref{sec:n3}. On a sphere-block landscape the reduced system has $n + 1$ coordinates, the block totals at distances $0, \dots, n$. Its two parts are explicit.
\begin{itemize}
\item \textbf{Mutation} between spheres is the OneMax distance kernel. From distance $j$, flipping $a$ of the $j$ differing bits and $b$ of the $n - j$ agreeing bits leads to distance $j - a + b$:
\begin{equation*}
\widetilde{M}_{j \to j'} = \sum_{a-b \,=\, j-j'} \binom{j}{a}\binom{n-j}{b}\; p^{\,a+b}(1-p)^{\,n-a-b} .
\end{equation*}
\item \textbf{Selection} is a binary tournament among the $n + 1$ spheres, ranked by the sphere order of the landscape. Two members of the same sphere tie at the block level.
\end{itemize}

The mutation part is the same for every sphere-block landscape with a given $n$ and $p$. The landscapes differ only in the ranking used by the tournament. This is the precise sense in which they share one geometry: the same partition and mutation quotient, with selection dynamics that differ only through the ordering of the blocks.

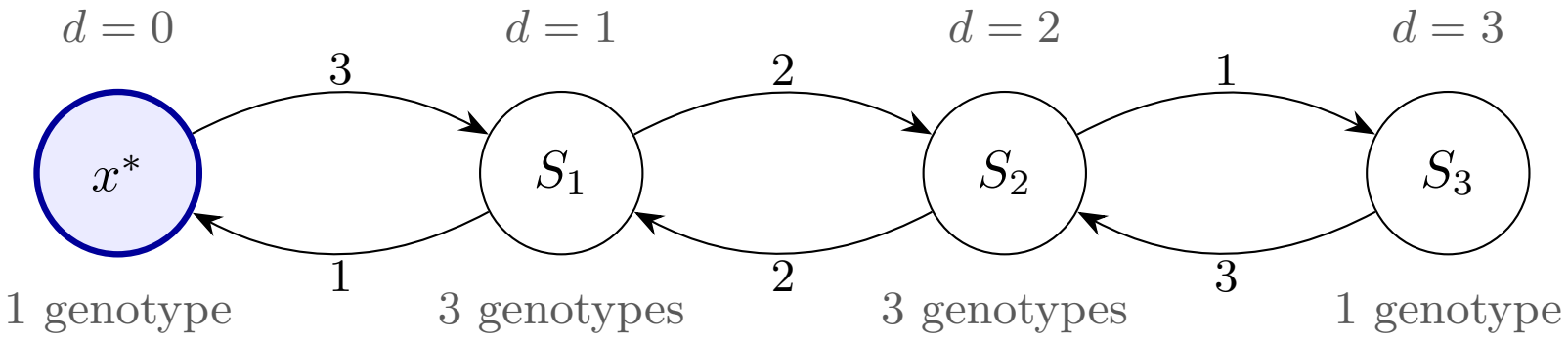
\begin{figure}[t]
\centering
\begin{tikzpicture}[
  blk/.style={circle,draw,minimum size=11mm,inner sep=0pt,font=\small},
  opt/.style={blk,very thick,fill=blue!8,draw=blue!60!black},
  arr/.style={-{Stealth[length=2mm]},thin},
  lab/.style={font=\footnotesize,inner sep=1.5pt},
  note/.style={font=\footnotesize,text=black!65}]
  \node[opt] (s0) at (0,0) {$\xs$};
  \node[blk] (s1) at (3,0) {$S_1$};
  \node[blk] (s2) at (6,0) {$S_2$};
  \node[blk] (s3) at (9,0) {$S_3$};
  \foreach \x/\d in {0/0,3/1,6/2,9/3} \node[note] at (\x,1.0) {$d = \d$};
  \node[note] at (0,-0.95) {1 genotype};
  \node[note] at (3,-0.95) {3 genotypes};
  \node[note] at (6,-0.95) {3 genotypes};
  \node[note] at (9,-0.95) {1 genotype};
  \draw[arr] (s0) to[bend left=28] node[lab,above] {3} (s1);
  \draw[arr] (s1) to[bend left=28] node[lab,below] {1} (s0);
  \draw[arr] (s1) to[bend left=28] node[lab,above] {2} (s2);
  \draw[arr] (s2) to[bend left=28] node[lab,below] {2} (s1);
  \draw[arr] (s2) to[bend left=28] node[lab,above] {1} (s3);
  \draw[arr] (s3) to[bend left=28] node[lab,below] {3} (s2);
\end{tikzpicture}
\caption{Quotient of a sphere-block landscape at $n = 3$: four blocks. Arc labels give the number of neighbours each member of the source block has in the target block. All $3!$ sphere orders share this weighted mutation quotient; selection depends on their fitness ordering.}
\label{fig:sphere}
\end{figure}

Figure~\ref{fig:sphere} shows this quotient for $n = 3$. By the neighbour counts in the proof of Lemma~\ref{lem:spheres}, the quotient graph is a weighted path. It fixes how mutation moves mass between the spheres, but not which sphere selection prefers; that is set by the landscape's ranking.

\subsection{How many there are}\label{sec:count}

Two landscapes lie in the same symmetry class when one is obtained from the other by an automorphism of the hypercube, that is, a translation $x \mapsto x \oplus a$ followed by a permutation of the bit positions. The automorphism group has order $2^n n!$, and the 840 classes used in Section~\ref{sec:comp} are its orbits on the $8!$ one-to-one rankings of three-bit genotypes. The count of sphere-block classes takes three steps.
\begin{itemize}
\item \emph{Counting with the optimum fixed.} Fix $\xs$. A one-to-one sphere-block landscape is determined by an order of the $n$ spheres $S_1, \dots, S_n$ below $\xs$, and by an order of the $\binom{n}{j}$ points of each sphere $S_j$ within the run of ranks it occupies. This gives $n! \prod_j \binom{n}{j}!$ landscapes with optimum $\xs$, and $2^n n! \prod_j \binom{n}{j}!$ in total.
\item \emph{Invariance.} An automorphism $g$ preserves Hamming distance, so it maps the spheres about $\xs$ onto the spheres about $g(\xs)$ and keeps the order in which they are ranked. The sphere-block landscapes are therefore a union of orbits.
\item \emph{Free action.} If $g$ fixes a one-to-one landscape, $f \circ g = f$, then $g$ fixes every genotype because $f$ is injective, so $g$ is the identity. Every orbit of one-to-one landscapes therefore has exactly $2^n n!$ members.
\end{itemize}
Dividing the total in step~1 by the orbit size in step~3, the number of symmetry classes of one-to-one sphere-block landscapes is
\begin{equation*}
\prod_{j=1}^{n} \binom{n}{j}! ,
\end{equation*}
which is $3! \cdot 3! \cdot 1! = 36$ for $n = 3$ and $4! \cdot 6! \cdot 4! \cdot 1! = 414{,}720$ for $n = 4$.

The same argument with the order of the spheres held fixed shows that each of the $n!$ orders contributes $\prod_j \binom{n}{j}! / n!$ classes, because automorphisms preserve the order. At $n = 3$ this is 6 classes per order. The six orders have different violation counts, 0, 3, 6, 9, 12 and 15, which is why Section~\ref{sec:geometry} finds exactly six sphere-block classes at each of these values. Ranking the spheres by increasing distance from $\xs$ gives the monotonic Hamming sphere landscapes, which are therefore a fraction $1/n!$ of the sphere-block classes; the reverse order gives traps.

Applied to all $(2^n)!$ rankings, the free-action argument gives $(2^n)! / (2^n n!) = (2^n - 1)! / n!$ classes of one-to-one landscapes: 840 at $n = 3$ and 54,486,432,000, about $5.4 \times 10^{10}$, at $n = 4$. Sphere-block landscapes are therefore rare: 36 of 840 at $n = 3$, and 414,720 of about $5.4 \times 10^{10}$ at $n = 4$, roughly one class in 131,000.

\subsection{Landscapes that are not sphere-block}\label{sec:notsb}

When the sphere partition is not fitness-contiguous, the coarsest compatible partition isolating $\xs$ is a proper refinement of it. At $n = 3$ the coarsest such partition has 4 blocks in 36 classes, 6 blocks in 192 classes and 8 blocks in 612 classes. For most landscapes, then, the only compatible genotype partition isolating $\xs$ under tournament selection with mutation is the discrete partition, so there is no reduction beyond the trivial one described in Section~\ref{sec:lumpings}.

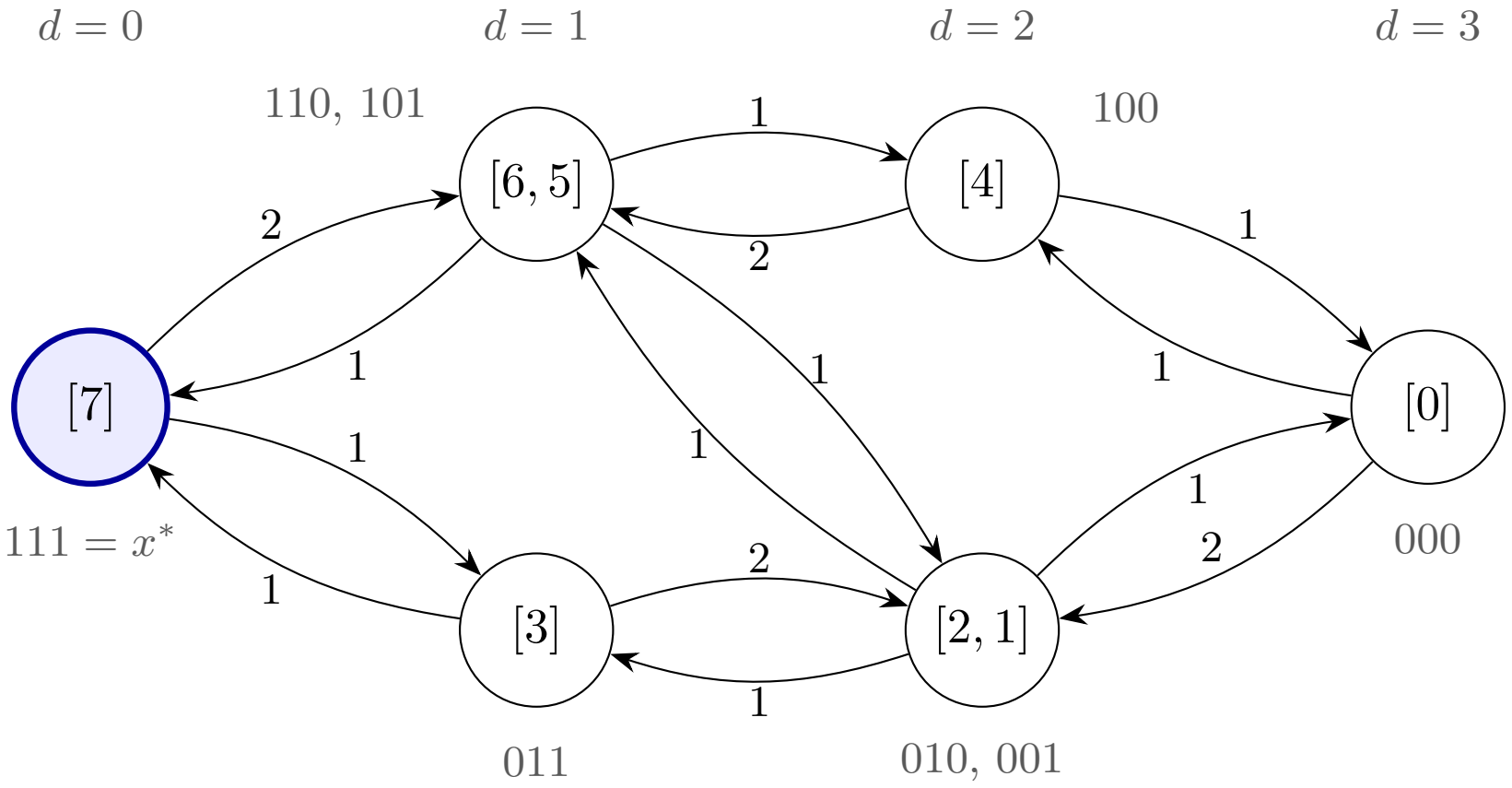
\begin{figure}[t]
\centering
\begin{tikzpicture}[
  blk/.style={circle,draw,minimum size=11mm,inner sep=0pt,font=\small},
  opt/.style={blk,very thick,fill=blue!8,draw=blue!60!black},
  arr/.style={-{Stealth[length=2mm]},thin},
  lab/.style={font=\footnotesize,inner sep=1.2pt},
  note/.style={font=\footnotesize,text=black!65}]
  \node[opt] (b0) at (0,0)    {$[7]$};
  \node[blk] (b1) at (3.2,1.6)  {$[6,5]$};
  \node[blk] (b3) at (3.2,-1.6) {$[3]$};
  \node[blk] (b2) at (6.4,1.6)  {$[4]$};
  \node[blk] (b4) at (6.4,-1.6) {$[2,1]$};
  \node[blk] (b5) at (9.6,0)  {$[0]$};
  \foreach \x/\d in {0/0,3.2/1,6.4/2,9.6/3} \node[note] at (\x,2.75) {$d = \d$};
  \node[note] at (0,-0.95) {$111 = \xs$};
  \node[note,anchor=east] at (2.55,2.15) {110, 101};
  \node[note] at (3.2,-2.55) {011};
  \node[note,anchor=west] at (7.05,2.15) {100};
  \node[note] at (6.4,-2.55) {010, 001};
  \node[note] at (9.6,-0.95) {000};
  \draw[arr] (b0) to[bend left=18] node[lab,above left] {2} (b1);
  \draw[arr] (b1) to[bend left=18] node[lab,below right] {1} (b0);
  \draw[arr] (b0) to[bend left=18] node[lab,above right] {1} (b3);
  \draw[arr] (b3) to[bend left=18] node[lab,below left] {1} (b0);
  \draw[arr] (b1) to[bend left=18] node[lab,above] {1} (b2);
  \draw[arr] (b2) to[bend left=18] node[lab,below] {2} (b1);
  \draw[arr] (b3) to[bend left=18] node[lab,above] {2} (b4);
  \draw[arr] (b4) to[bend left=18] node[lab,below] {1} (b3);
  \draw[arr] (b1) to[bend left=14] node[lab,pos=0.5,right=1pt] {1} (b4);
  \draw[arr] (b4) to[bend left=14] node[lab,pos=0.5,left=1pt] {1} (b1);
  \draw[arr] (b2) to[bend left=18] node[lab,above right] {1} (b5);
  \draw[arr] (b5) to[bend left=18] node[lab,below left] {1} (b2);
  \draw[arr] (b4) to[bend left=18] node[lab,below right] {1} (b5);
  \draw[arr] (b5) to[bend left=18] node[lab,above left] {2} (b4);
\end{tikzpicture}
\caption{Coarsest compatible partition isolating $\xs$ for standard binary coding at $n = 3$: six blocks. Blocks are labelled by fitness, with their members beside them; arc labels give the number of neighbours each member of the source block has in the target block. Sphere $S_1 = \{110, 101, 011\}$ holds fitness 6, 5, 3 and $S_2 = \{100, 010, 001\}$ holds 4, 2, 1: the runs interleave, so both spheres split. The six blocks are the orbits of swapping the two low-order bits.}
\label{fig:binary}
\end{figure}

Figure~\ref{fig:binary} gives an example. Under standard binary coding of 0 to 7, with fitness equal to the decoded value and $\xs = 111$, the spheres $S_1$ and $S_2$ hold interleaved runs of ranks, so the sphere partition is not fitness-contiguous. The coarsest compatible partition isolating $\xs$ has six blocks: it splits each of $S_1$ and $S_2$ into two blocks, and its blocks are the orbits of the automorphism that swaps the two low-order bits. The corresponding $r = 2$ finite-population quotient of the two-member tournament GA has $(k - 1)k/2 + 1 = 16$ states, the value in Table~\ref{tab:n3}.

\section{Finite populations, proportional selection and quotient graphs}\label{sec:finite-prop}

\subsection{Finite populations}\label{sec:finite}

So far, compatibility has concerned the deterministic infinite-population map $G$ on genotype frequencies. We now ask when the same partition gives an exact lumping of the finite-population Markov chain. Consider a generational GA with population size $r$ in which the next population is $r$ independent draws from $G(q)$, where $q$ is the current population. Vose (1999, Theorem~17.7, pp.~192--193) shows that if $G$ is compatible with $\pi$ then so is this chain: from any two populations with the same block totals, the probability of moving to a population with given block totals is the same (we then say that the chain is compatible with $\pi$). Theorem~17.8 of the same chapter identifies the resulting quotient chain with random heuristic search on block totals. Good et al.\ (2016, Theorem~2.1) give the forward direction for a wider family of finite models. Vose (1999, Exercise~8, p.~193) poses a closely related converse as an exercise. For $G = M \circ T$ the converse has a short direct proof, given below, and it requires $r \ge 2$.

\begin{corollary}\label{cor:finite}
Under the hypotheses of Theorem~\ref{thm:main}(b), for every population size $r \ge 2$ the generational tournament GA without crossover is compatible with $\pi$ if and only if $\pi$ is equitable and fitness-contiguous. For $r = 1$ it is compatible if and only if $\pi$ is equitable.
\end{corollary}

\begin{proof}
If $\pi$ is equitable and fitness-contiguous, $G$ is compatible by Theorem~\ref{thm:main}, and the chain is compatible by Vose (1999, Theorem~17.7).

Conversely, suppose the chain is compatible with $\pi$. The next population $\tau(x)$ is the average of $r$ independent basis vectors drawn from $G(x)$, so $E[\tau(x)] = G(x)$ and $E[\Xi\tau(x)] = \Xi G(x)$. Compatibility makes the distribution of $\Xi\tau(x)$, and hence its mean, depend only on $\Xi x$. So $\Xi G(x) = \Xi G(y)$ whenever $x$ and $y$ are populations of size $r$ with $\Xi x = \Xi y$. Fix genotypes $a \equiv a'$ and $b$, and put $v = e_a - e_{a'}$. Two choices of populations give the converse.

First, take the uniform populations $x = e_a$ and $y = e_{a'}$. Selection leaves a uniform population unchanged, $T(e_h) = B(e_h, e_h) = e_h$, so $G(e_a) - G(e_{a'}) = Mv$ and therefore $\Xi M v = 0$.

Second, take $x = (e_a + (r - 1)e_b)/r$ and $y = (e_{a'} + (r - 1)e_b)/r$. They have the same block totals, and they exist only when $r \ge 2$. Since $B$ is bilinear and symmetric,
\begin{equation*}
G(x) - G(y) = M\,B(x - y,\; x + y) = \frac{1}{r^{2}}\, M\big( B(v,\, e_a + e_{a'}) + 2(r-1)\, B(v,\, e_b) \big),
\end{equation*}
and $B(v, e_a + e_{a'}) = B(e_a, e_a) - B(e_{a'}, e_{a'}) = v$. Applying $\Xi$ and using the first step gives $2(r - 1)\, \Xi M B(e_b, v) = 0$, so $\Xi M B(e_b, v) = 0$ for every genotype $b$ and every difference $v$ of this kind. The basis vectors $e_b$ span $\R^N$, these differences span $K$, and $B$ is bilinear, so $\Xi M B(x, v) = 0$ for all $x$ in $\R^N$ and $v$ in $K$. This is condition~\eqref{eq:criterion} of Lemma~\ref{lem:criterion}, so $G$ is compatible, and Theorem~\ref{thm:main} shows that $\pi$ is equitable and fitness-contiguous.

For $r = 1$ only the first step is available. The tournament then always returns the single member, the chain is a random walk under $M$, and by Lemma~\ref{lem:mutation} it is compatible exactly when $\pi$ is equitable.
\end{proof}

If $\pi$ has $k$ blocks with $\{\xs\}$ alone, and populations containing $\xs$ are absorbing, the reduced chain has one state per multiset of $r$ non-optimal blocks, plus absorption:
\begin{equation*}
\binom{r+k-2}{r} + 1 \ \text{states}, \qquad \text{which is } \tfrac{(k-1)k}{2} + 1 \text{ for } r = 2 .
\end{equation*}
The two-member GA with tournament selection and no crossover studied by Wilson (2026) is the case $r = 2$: each child is an independent draw from $G$ of the current pair. On a one-to-one sphere-block landscape $k = n + 1$ and the chain has $n(n+1)/2 + 1$ states, in agreement with the sorted-distance chain of that paper once absorbing states are merged.

Corollary~\ref{cor:finite} concerns reductions induced by partitions of the genotypes. A population chain could in principle have other exact lumpings. Section~\ref{sec:comp} shows that for $r = 2$ and $n = 3$ it has none.

\subsection{Fitness-proportional selection}\label{sec:prop}

\begin{corollary}\label{cor:prop}
Let fitness be positive, not necessarily one-to-one, and let $0 < p < 1$ with $p \ne 1/2$. Proportional selection followed by bitwise mutation, without crossover, is compatible with a partition $\pi$ if and only if $\pi$ is equitable and fitness is constant on every block, or $\pi$ is the trivial partition with a single block.
\end{corollary}

\begin{proof}
This is the bitwise case of Rowe, Vose and Wright (2005a, Theorem~2); we give a self-contained proof. Write $T$ for proportional selection. If fitness is constant on blocks, $T$ is compatible, since the block totals after selection are $f_b Q_b / \sum_c f_c Q_c$, where $Q$ is the vector of block totals and $f_b$ the fitness of block $b$; if moreover $\pi$ is equitable, $M$ is compatible by Lemma~\ref{lem:mutation}, and so is $G$.

Conversely, suppose $G$ is compatible. For $a \equiv b$ the uniform populations $e_a$ and $e_b$ have the same block totals and are fixed by $T$, so $\Xi M e_a = \Xi M e_b$; hence $MK \subseteq K$, and $\pi$ is equitable by Lemma~\ref{lem:mutation}. Suppose now that some block contains $a$ and $b$ with $f_a \ne f_b$, put $u = \Xi M e_a$, and let $c$ be any genotype, with $w = \Xi M e_c$. The populations $(e_a + e_c)/2$ and $(e_b + e_c)/2$ have the same block totals, and after selection and mutation their block totals are
\begin{equation*}
\frac{f_a u + f_c w}{f_a + f_c} \qquad\text{and}\qquad \frac{f_b u + f_c w}{f_b + f_c} .
\end{equation*}
These differ by $\dfrac{f_c (f_a - f_b)}{(f_a + f_c)(f_b + f_c)}\,(u - w)$, and this coefficient is nonzero because $f_a \ne f_b$ and $f_c > 0$. So $w = u$ for every $c$: the columns of $\Xi M$ coincide, that is, $\Xi M z = 0$ for every $z$ that sums to zero. $M$ is invertible and preserves the space of such vectors, so that space lies in $K$. Since $K$ is contained in it, $K$ is the whole space and $\pi$ has one block.
\end{proof}

\subsection{Quotient graphs as the proportional-selection case}\label{sec:qg}

Corollary~\ref{cor:prop} shows that under proportional selection every compatible partition other than the one-block partition keeps each block inside one fitness level. The natural candidate is therefore the coarsest equitable partition with this property. Let $\rho_f$ denote the partition of $\Omega$ into fitness levels. Among the equitable partitions that refine $\rho_f$ there is a unique coarsest one. If $\pi$ and $\pi'$ are equitable refinements of $\rho_f$, their join $\pi \vee \pi'$ still refines $\rho_f$, and it is equitable by the argument in the proof of Proposition~\ref{prop:unique}: $K_{\pi\vee\pi'} = K_\pi + K_{\pi'}$, $A$ maps this sum into itself, and Lemma~\ref{lem:mutation} applies. The set of equitable refinements of $\rho_f$ is finite and nonempty, since the discrete partition is equitable. The join of all of them is therefore equitable and is their unique coarsest member. Denote this partition by $\sigma$. Equitable partition refinement (colour refinement) started from $\rho_f$ computes $\sigma$.

We call the blocks of $\sigma$ the search-neutral sets and the corresponding quotient the search-neutral quotient graph. This is the partition underlying the quotient graphs of Wilson and Kaur (2008, 2009). Remark~\ref{rem:earlier} below distinguishes this equitable-partition definition from the definition given in the earlier work.

\begin{proposition}[minimality of the search-neutral quotient]\label{prop:sigma}
Let fitness be positive and nonconstant, and let $0 < p < 1$ with $p \ne 1/2$. Under fitness-proportional selection followed by bitwise mutation, without crossover, $\sigma$ is compatible, and every compatible partition other than the one-block partition refines $\sigma$. Hence $\sigma$ is the unique coarsest compatible partition having more than one block.
\end{proposition}

\begin{proof}
By construction, $\sigma$ is equitable and fitness is constant on each of its blocks. Corollary~\ref{cor:prop} therefore implies that $\sigma$ is compatible.

Now let $\pi$ be any compatible partition with more than one block. By Corollary~\ref{cor:prop}, $\pi$ is equitable and fitness is constant on every block of $\pi$. Hence $\pi$ refines $\rho_f$, so $\pi$ is an equitable refinement of the fitness-level partition. Since $\sigma$ is the coarsest equitable refinement of $\rho_f$, it follows that $\pi \preceq \sigma$. Thus every compatible partition with more than one block refines $\sigma$.
\end{proof}

The one-block partition is compatible because its only block total is identically one, but its quotient contains no information about the distribution of the population. The assumption that fitness is nonconstant ensures that $\sigma$ itself has more than one block.

\begin{remark}[relation to the earlier definition]\label{rem:earlier}
Wilson and Kaur (2008) define a search-neutral set as a set of fitness-neutral genotypes with the same phenotypic search distribution $\Phi_X = FMX$, where $F$ is their genotype-to-fitness matrix (written $A$ there; here $A$ is the adjacency matrix). Because the hypercube is distance-regular, every equitable refinement of the fitness levels satisfies this condition, so $\sigma$ refines the partition it defines. The converse fails: for fitness $2, 1, 1, 1, 2, 0, 1, 0$ on $000, \dots, 111$, the genotypes $001$ and $110$ have the same $\Phi_X$ at every mutation rate, yet $\sigma$ is the discrete partition. By Proposition~\ref{prop:sigma}, the partition defined by equal phenotypic search distributions is compatible only when it coincides with $\sigma$, as it does on every example in Wilson and Kaur (2008, 2009).
\end{remark}

Theorems~\ref{thm:main} and~\ref{thm:ties} say what changes under tournament selection: blocks need not have constant fitness, only level-contiguous fitness. Table~\ref{tab:schemes} compares the two schemes.

\begin{table}[t]
\centering
\small
\caption{Exact genotype-level reductions under the two selection schemes, with bitwise mutation ($0 < p < 1$, $p \ne 1/2$) and no crossover.}
\label{tab:schemes}
\begin{tabularx}{\textwidth}{@{}>{\raggedright\arraybackslash}p{2.4cm}>{\raggedright\arraybackslash}p{3.8cm}>{\raggedright\arraybackslash}X@{}}
\toprule
Selection & A partition gives an exact reduction if and only if it is & Coarsest exact reduction, and the condition it is taken under \\
\midrule
Fitness-proportional & equitable and fitness-constant & $\sigma$, the coarsest compatible partition with more than one block (Proposition~\ref{prop:sigma}). It need not isolate an optimum: genotypes of equal optimal fitness may share a block. For one-to-one fitness $\sigma$ is the discrete partition. \\
\addlinespace
Binary tournament & equitable and level-contiguous (fitness-contiguous for one-to-one fitness) & Among partitions with $\{\xs\}$ as a block: at least $n + 1$ blocks, with equality exactly when the landscape is sphere-block, and then the reduction is the sphere partition (Corollary~\ref{cor:smallest}). \\
\bottomrule
\end{tabularx}
\end{table}

The comparison has a practical reading. On a one-to-one landscape, every fitness-constant block is a singleton, so apart from the one-block partition proportional selection admits only the discrete genotype partition and hence no genotype-level reduction. Tournament selection admits one whenever the ranking is aligned with an equitable partition. How much exact structure a representation has is therefore a property of the representation together with the selection scheme, not of the representation alone.

Theorem~\ref{thm:ties} extends the tournament characterization to many-to-one fitness, the natural setting of neutrality. The search-neutral partition $\sigma$ is compatible under tournament selection as well, but there it need not be the coarsest compatible partition (Section~\ref{sec:ties}). The quotient graphs of Wilson and Kaur (2008, 2009) are therefore exact models under both selection schemes, and the coarsest ones under proportional selection.

\section{Computational verification and the separation of structure from difficulty}\label{sec:comp}

All computations are exact Markov chain calculations, not simulations. The code is described under Code availability at the end of the paper. Unless stated otherwise the mutation rate is $p = 0.1$. $E[T]$ denotes the expected number of generations until the optimum first appears, averaged uniformly over all initial states of the full chain: all $2^n$ genotypes for the (1+1)~EA and all $4^n$ ordered pairs for the two-member GAs, with $T = 0$ for states that already contain the optimum. Runs with proportional selection use the fitness values $1, \dots, 2^n$, the ranks shifted to be positive as Corollary~\ref{cor:prop} requires.

\subsection{Exhaustive computational validation at \texorpdfstring{$n = 3$}{n = 3}}\label{sec:n3}

Although Theorem~\ref{thm:main} is analytic, exhaustive enumeration at $n = 3$ provides an independent check of both the implementation and the characterization. The $8!$ one-to-one rankings of three-bit genotypes fall into 840 classes under the 48 automorphisms of the cube. The set of 8 genotypes has 4,140 partitions. For each of the $840 \times 4{,}140 = 3{,}477{,}600$ pairs we tested compatibility of $G = M \circ T$ directly from the criterion of Lemma~\ref{lem:criterion} and compared it with the predicate ``equitable and fitness-contiguous''. Table~\ref{tab:exhaustive} gives the results.

\begin{table}[t]
\centering
\small
\caption{Exhaustive check of Theorem~\ref{thm:main} at $n = 3$: compatibility of $G = M \circ T$ computed from the criterion of Lemma~\ref{lem:criterion}, compared with the predicate ``equitable and fitness-contiguous'', for every one-to-one landscape class and every partition.}
\label{tab:exhaustive}
\begin{tabular}{@{}lrrrr@{}}
\toprule
Mutation rate & Classes tested & Pairs tested & Compatible pairs & Disagreements with Theorem~\ref{thm:main} \\
\midrule
$p = 0.1$ & 840 & 3,477,600 & 2,768 & 0 \\
$p = 0.3$ & 840 & 3,477,600 & 2,768 & 0 \\
$p = 0.7$ & 840 & 3,477,600 & 2,768 & 0 \\
$p = 0.5$ & 840 & 3,477,600 & all & excluded case \\
\bottomrule
\end{tabular}
\end{table}

At $p = 1/2$ every partition is compatible, as Remark~\ref{rem:rates} predicts, because mutation sends every population to the uniform one.

Theorem~\ref{thm:main}(a) for other invertible $M$ (Section~\ref{sec:other}) was checked the same way on 120 classes and all 4,140 partitions, for three kinds of $M$: the complement map ($p = 1$), mixtures $(1 - \varepsilon)I + \varepsilon P$ of the identity with the permutation matrix $P$ of a hypercube automorphism, and diagonally dominant random stochastic matrices. In every case the compatible partitions are exactly the fitness-contiguous ones with $MK \subseteq K$.

The coarsest compatible partition that isolates the optimum has 4 blocks in 36 classes, 6 blocks in 192 classes and 8 blocks (the discrete partition, so no reduction) in 612 classes. The 36 classes are exactly the sphere-block classes, which matches both Corollary~\ref{cor:smallest} and the count of Section~\ref{sec:count}, since $3! \times 3! \times 1! = 36$.

For many-to-one fitness only the weak order of the fitness values matters to tournament selection. There are 545,835 weak orders of the eight genotypes, falling into 11,991 classes under the automorphisms of the cube; these include the 840 one-to-one classes and the constant function. For all $11{,}991 \times 4{,}140 = 49{,}642{,}740$ pairs at $p = 0.1$, the partitions compatible with $G$ are exactly the equitable, level-contiguous ones (Theorem~\ref{thm:ties}), and the partitions compatible with $T$ alone are exactly the level-contiguous ones (Lemma~3$'$). On 600 randomly chosen classes at $p = 0.3$ and at $p = 0.7$ there are again no disagreements.

The exhaustive enumeration also independently confirms the consequences stated after Theorem~\ref{thm:ties}. Among the 8,157 classes with a unique optimum, the compatible partitions isolating $\xs$ are closed under joins, so the coarsest one is unique (Proposition~\ref{prop:unique}); it never has fewer than $4 = n + 1$ blocks, and it has exactly 4 in precisely the 217 classes that are sphere-block (Corollary~\ref{cor:smallest}). In 5,091 of the 11,990 non-constant classes some compatible partition does not refine $\sigma$. For example, with fitness 2 at $111$, 1 at $110$ and 0 elsewhere, $\sigma$ has the six blocks $\{000\}$, $\{001\}$, $\{010, 100\}$, $\{011, 101\}$, $\{110\}$, $\{111\}$, while the blocks $\{000, 001\}$, $\{010, 011, 100, 101\}$, $\{110, 111\}$, which group the genotypes by the number of ones in their first two bits and are therefore equitable, form a compatible partition strictly coarser than $\sigma$; its last block merges two whole fitness levels.

\subsection{Coarsest lumpings of the algorithm chains}\label{sec:lumpings}

Independently of the theorem, we built the full Markov chain of each algorithm and computed its coarsest exact lumping that separates absorbed from non-absorbed states, by partition refinement. This asks a stronger question than Theorem~\ref{thm:main}: it allows any lumping of population states, not only those induced by a partition of the genotypes.

Two state counts appear in Tables~\ref{tab:n3} and~\ref{tab:n4}, and a third is implicit.
\begin{itemize}
\item \textbf{Full chain:} the chain as the algorithm runs. For the (1+1)~EA its state is the current genotype, so it has $2^n$ states (8 at $n = 3$). For the two-member GAs its state is the ordered pair of members, so it has $(2^n)^2$ states (64 at $n = 3$).
\item \textbf{Trivial reduction:} two lumpings that are available for every landscape and say nothing about it. The two members are exchangeable, so their order can be dropped, leaving the 36 unordered pairs; and hitting time only asks whether $\xs$ has been found, so the 8 pairs that contain $\xs$ merge into one absorbing state. This leaves $36 - 8 + 1 = 29$ states at $n = 3$ and 121 at $n = 4$, which is $(k - 1)k/2 + 1$ with $k = 2^n$, the value for the discrete partition. For the (1+1)~EA the trivial reduction is the full chain itself.
\item \textbf{Landscape-dependent reduction:} any size below the trivial one, such as 7 or 16 for the tournament GA.
\end{itemize}

Throughout Section~\ref{sec:comp}, no reduction means that the coarsest lumping is the trivial one; equivalently, the only compatible genotype partition isolating $\xs$ is the discrete partition.

For the two-member tournament GA without crossover, the coarsest lumping has exactly $(k - 1)k/2 + 1$ states in all 840 classes, where $k$ is the size of the coarsest compatible genotype partition isolating the optimum. This is a computational finding, not a corollary of Theorem~\ref{thm:main}: at $n = 3$ and $r = 2$, arbitrary lumpings of population states give no further reduction.

Table~\ref{tab:n3} gives the sizes for three familiar encodings of the integers 0 to 7 with fitness equal to the decoded value.

\begin{table}[t]
\centering
\small
\caption{Number of states in the coarsest exact lumping of each algorithm chain at $n = 3$ and $p = 0.1$, for three encodings of the integers 0 to 7 with fitness equal to the decoded value (HSE: Hamming sphere encoding). For the GAs the trivial reduction has 29 states.}
\label{tab:n3}
\begin{tabular}{@{}lrrrr@{}}
\toprule
Algorithm & Full chain & HSE & Standard binary & Gray \\
\midrule
(1+1) EA & 8 & 4 & 6 & 8 \\
Tournament, no crossover & 64 & 7 & 16 & 29 \\
Tournament, uniform crossover & 64 & 10 & 19 & 29 \\
Tournament, one-point crossover & 64 & 29 & 29 & 29 \\
Proportional, no crossover & 64 & 29 & 29 & 29 \\
\bottomrule
\end{tabular}
\end{table}

Four observations follow.
\begin{itemize}
\item The tournament row agrees with the genotype-partition quotients predicted by Theorem~\ref{thm:main} and Corollary~\ref{cor:finite}: 7, 16 and 29 correspond to $k = 4$, 6 and 8.
\item Uniform crossover keeps a reduction on the same landscapes but with more states. One-point crossover removes it. This is consistent with Rowe, Vose and Wright (2005b), who show that unitation classes are compatible with mutation but not with crossover in general. Neither crossover row is covered by Theorem~\ref{thm:main}.
\item Under proportional selection the size is 29, the trivial reduction, for all 840 classes, as Corollary~\ref{cor:prop} predicts: a one-to-one landscape has no fitness-constant blocks beyond singletons, so no landscape-dependent reduction exists.
\item The (1+1)~EA is not an instance of $G$ and follows a different rule (Section~\ref{sec:discussion}).
\end{itemize}

\subsection{Four bits}\label{sec:n4}

At $n = 4$ the landscapes cannot be enumerated, but the possible quotients can. By Lemma~\ref{lem:spheres}, a compatible partition isolating $\xs$ refines the sphere partition, which leaves $15 \times 203 \times 15 = 45{,}675$ candidates. Exactly 22 of them are equitable, with block counts 5, 6, 7, 8, 9, 10, 12 and 16, occurring 1, 3, 1, 4, 3, 3, 6 and 1 times respectively. By Theorem~\ref{thm:main} the coarsest compatible partition of every one-to-one landscape is one of these 22, so the tournament pair chain induced by a genotype partition has 11, 16, 22, 29, 37, 46, 67 or 121 states, and 16 is the smallest for a landscape that is not sphere-block. The landscapes themselves we sampled.

\begin{table}[t]
\centering
\small
\caption{Number of states in the coarsest exact lumping at $n = 4$ and $p = 0.1$: sphere-block landscapes, the smallest size found on sampled landscapes that are not sphere-block (for the tournament GA without crossover, 16 is the exact minimum; see text), and two encodings of 0 to 15. For the GAs the trivial reduction has 121 states.}
\label{tab:n4}
\begin{tabular}{@{}lrrrrr@{}}
\toprule
Algorithm & Full chain & Sphere-block & \shortstack{Smallest found\\otherwise} & \shortstack{Standard\\binary} & Gray \\
\midrule
(1+1) EA & 16 & 5 & 6 & 12 & 16 \\
Tournament, no crossover & 256 & 11 & 16 & 67 & 121 \\
Tournament, uniform crossover & 256 & 18 & 29 & 77 & 121 \\
\bottomrule
\end{tabular}
\end{table}

Sphere-block landscapes were drawn across all 24 orderings of the four spheres, 480 for each algorithm, and gave the same size every time. The value 11 is $n(n+1)/2 + 1$, as Section~\ref{sec:finite} predicts. For landscapes that are not sphere-block we used single swaps of two ranks across spheres (3,000 for each algorithm) and uniform random rankings (50,000 for the EA, 5,000 for each GA). None reached the sphere-block size. Without crossover the single swaps reached 16 states, the exact minimum above. Almost all random rankings gave 121 states for both GAs, the trivial reduction of Section~\ref{sec:lumpings}. A few admitted a landscape-dependent reduction, far from the sphere-block size: 19 of 5,000 reached 67 states without crossover, and 22 of 5,000 reached 77 or 39 states with uniform crossover. Random rankings almost never line up with one of the 22 equitable partitions, which is why they found only 67 and 121 states without crossover. Corollary~\ref{cor:smallest} already proves this separation for the tournament GA at every $n$. The sample adds evidence for the EA and for uniform crossover, where we have no proof.

\subsection{Geometry fixes the model, ranking fixes difficulty}\label{sec:geometry}

A small exact quotient does not mean an easy landscape. Quotient size measures how far the dynamics can be reduced exactly, not how hard the landscape is: traps have the smallest exact model of all, yet they are the slowest sphere-block landscapes in Table~\ref{tab:extremes}. Table~\ref{tab:spearman} reports Spearman rank correlations with the expected hitting time $E[T]$ of the optimum. The violation count $v$ is the number of pairs of genotypes whose fitness order contradicts their distance to the optimum (Wilson, 2026), so $v = 0$ for a Hamming sphere encoding. The quotient-size column is weak evidence: at $n = 3$ quotient size takes only three values, and 612 of the 840 classes have the trivial one. The sphere-block family below gives the exact comparison.

\begin{table}[t]
\centering
\small
\caption{Spearman rank correlations with the expected hitting time $E[T]$ of the optimum, $p = 0.1$.}
\label{tab:spearman}
\begin{tabular}{@{}lrr@{}}
\toprule
Setting & Quotient size vs $E[T]$ & Violation count vs $E[T]$ \\
\midrule
$n = 3$, (1+1) EA, 840 classes & $-0.05$ & $+0.80$ \\
$n = 3$, tournament, no crossover & $-0.02$ & $+0.94$ \\
$n = 3$, tournament, uniform crossover & $-0.02$ & $+0.95$ \\
$n = 3$, proportional, no crossover & undefined (constant size) & $+0.99$ \\
$n = 4$, (1+1) EA, 50,000 random & $+0.02$ & $+0.59$ \\
$n = 4$, tournament, 5,000 random & $+0.00$ & $+0.92$ \\
\bottomrule
\end{tabular}
\end{table}

The sphere-block family makes the point directly (Table~\ref{tab:extremes}). All of its members have the same partition and mutation quotient, yet their hitting times cover almost the whole range.

\begin{table}[t]
\centering
\small
\caption{Fastest and slowest expected hitting time $E[T]$ over all one-to-one sphere-block landscapes, computed exactly from the $n!$ sphere orders, $p = 0.1$. In every row the fastest order is the monotone one and the slowest is the reverse (traps).}
\label{tab:extremes}
\begin{tabular}{@{}rrrrr@{}}
\toprule
$n$ & (1+1) EA, fastest & (1+1) EA, slowest & Tournament GA, fastest & Tournament GA, slowest \\
\midrule
3 & 13.78 & 701.6 & 7.56 & 25.69 \\
4 & 18.00 & 8,455.1 & 12.52 & 68.46 \\
5 & 22.30 & 92,355.9 & 19.56 & 166.70 \\
6 & 26.78 & 962,339 & 29.96 & 388.60 \\
7 & 31.53 & $9.81 \times 10^{6}$ & 45.91 & 885.49 \\
8 & 36.60 & $9.91 \times 10^{7}$ & 71.21 & 1,990.92 \\
\bottomrule
\end{tabular}
\end{table}

The sphere-level chains depend only on the order of the spheres (Section~\ref{sec:sbquotient}), so Table~\ref{tab:extremes} is exact over all one-to-one sphere-block landscapes, for example over all 414,720 classes at $n = 4$, not a sample. At $n = 3$ these extremes are also the extremes over all 840 classes. The 36 sphere-block classes split evenly over the six orderings of the spheres, with violation counts 0, 3, 6, 9, 12 and 15. The fastest are the Hamming sphere encodings, where fitness decreases with distance to the optimum. The slowest are traps, where it increases. The same pattern holds at $p = 1/n$, $0.3$ and $0.45$ for every $n$ from 3 to 8. It needs $p < 1/2$: at $p = 0.55$ it reverses, and at $p = 0.7$ the extreme orders for $n \ge 5$ are no longer simply the monotone order and its reverse. We conjecture that the pattern holds for every $n$ when $p < 1/2$ (Section~\ref{sec:open}).

The two properties are therefore separate. The partition (which genotypes may be merged) fixes the size of the exact model. For a fixed sphere partition and mutation quotient, the ordering of the blocks determines the resulting hitting time.

\subsection{Agreement with earlier exact values}\label{sec:agreement}

The chains reproduce the hitting times reported by Wilson (2026) for the Hamming sphere encoding at $n = 3$ and $p = 0.1$: 13.775 for the (1+1)~EA, 7.559 for the tournament GA without crossover, 7.236 with uniform crossover and, with the fitness values $0, \dots, 7$ used there, 7.421 for proportional selection without crossover (8.074 with the fitness values $1, \dots, 8$ used in this section). In each case the value computed on the lumped chain equals the value computed on the full chain to numerical precision.

\section{Discussion, limitations and open problems}\label{sec:discussion}

\subsection{What the result says about representation}\label{sec:representation}

A representation assigns genotypes to solutions, and so fixes which fitness ranking sits on the hypercube. Theorem~\ref{thm:main} turns the question ``does this representation admit a small exact model of the search?'' into a combinatorial one: is there an equitable partition of the hypercube whose blocks are runs of consecutive ranks? The answer depends on the representation and the selection scheme together. The same one-to-one landscape that has an exact model on $n + 1$ blocks under tournament selection has none under proportional selection (Corollary~\ref{cor:prop}). Table~\ref{tab:n3} compares Gray and binary codes and Hamming sphere encodings on this criterion. Grammar-based mappings, which motivated the quotient graphs of Wilson and Kaur (2009), can be compared the same way; we leave that to future work.

\subsection{Limitations}\label{sec:limitations}

\begin{itemize}
\item \textbf{Tie-breaking.} Theorem~\ref{thm:ties} assumes that ties in the tournament are broken uniformly at random. Other tie rules give other selection maps; Good et al.\ (2016) treat general win probabilities for selection alone, and the combination with mutation is not treated here.
\item \textbf{No crossover.} Section~\ref{sec:lumpings} shows that crossover changes the answer and that one-point crossover can remove all reduction at $n = 3$.
\item \textbf{Binary tournaments on the hypercube.} Step~1 extends to $k$-tournaments (Section~\ref{sec:other}), but the selection-only characterization for $k > 2$ is not proved here, and ranking and truncation selection are not treated. Rowe, Vose and Wright (2005a) show that contiguity is also the condition for ranking selection, so an extension looks plausible. Section~\ref{sec:other} covers $q$-ary strings; other mutation operators need their own version of Lemma~\ref{lem:mutation}.
\item \textbf{Generational model.} Corollary~\ref{cor:finite} covers populations sampled independently from $G(q)$. Elitist and steady-state schemes are outside it.
\item \textbf{The (1+1)~EA.} Every equitable and fitness-contiguous partition lumps the (1+1)~EA chain, in all 840 classes. The converse fails: in 420 classes the EA chain has coarser lumpings. Its coarsest lumping isolating the optimum has 4, 5, 6, 7 or 8 states in 36, 24, 176, 184 and 420 classes, against 4, 6 or 8 for the tournament GA. A characterization for the EA is open.
\item \textbf{Scale of the evidence.} The theorems hold for every $n$. The exhaustive checks are at $n = 3$. At $n = 4$ the possible quotients are enumerated exactly (Section~\ref{sec:n4}) but the landscapes are sampled, and the sphere-block hitting times in Table~\ref{tab:extremes} are exact for every $n$ up to 8.
\end{itemize}

\subsection{Open problems}\label{sec:open}

\begin{itemize}
\item Good et al.\ (2016) show that deciding whether a system has a nontrivial compatible aggregation is NP-complete in general. For Theorem~\ref{thm:main} the question is narrower: given a ranking of the hypercube, find the coarsest equitable partition into rank intervals. Its complexity in $n$ and in the size of the genotype space is open. Equitable partitions of the hypercube have been studied as perfect colorings (Fon-Der-Flaass, 2007), and results on their parameters may help.
\item Characterize the lumpings of the (1+1)~EA and of GAs with uniform crossover.
\item Prove that, for mutation rates $p < 1/2$ and among sphere-block landscapes, the monotone sphere order minimizes and the reverse order maximizes $E[T]$ for the tournament GA and the (1+1)~EA. The block chains differ only in the order of the blocks, so a coupling or stochastic-dominance argument on the block chain may work. Table~\ref{tab:extremes} confirms the pattern exactly for $n \le 8$ at $p = 0.1$, and it also holds at $p = 1/n$, $0.3$ and $0.45$; above $1/2$ it fails.
\item Characterize the partitions compatible with $k$-tournament selection alone for $k > 2$. With Section~\ref{sec:other}, this would extend Theorem~\ref{thm:main} to $k$-tournaments.
\item Count all compatible partitions across landscapes, rather than only classifying each landscape by its coarsest compatible partition. At $n = 3$, 228 of the 840 classes ($36 + 192$) admit a nontrivial compatible partition isolating the optimum.
\item Approximate versions. Real representations rarely satisfy the conditions exactly. A bound on the error of the reduced model when a partition is nearly equitable and nearly contiguous would make the criterion usable at realistic sizes.
\end{itemize}

\subsection{Relation to concurrent work}\label{sec:concurrent}

Liefooghe and Verel (2026) enumerate low-dimensional pseudo-Boolean landscapes up to rank, translation and rotation, and report the same 840 classes of injective three-bit landscapes. Their study concerns hill climbers and landscape features. It does not address lumpability or population-based selection, so the two works are complementary: theirs supplies the inventory, ours a structural property defined on it.

The Hamming sphere paper (Wilson, 2026) studies which landscapes are fastest. The present paper studies which landscapes have small exact models, and finds, at three bits, that the first question is answered inside the second: the fastest landscapes are one ordering of the sphere-block family.

\section{Conclusion}\label{sec:conclusion}

For one-to-one fitness on the binary hypercube, binary tournament selection followed by bitwise mutation admits an exact coarse-grained model on a partition of the genotypes if and only if the partition is equitable and fitness-contiguous. With ties broken uniformly at random the same holds for any fitness function, with level-contiguity in place of fitness-contiguity (Theorem~\ref{thm:ties}); this covers the neutral landscapes that quotient graphs were built for. The proof combines the differential coarse-graining criterion with an invariant-subspace characterization of mutation: the mutation matrix and the adjacency matrix of the hypercube have the same invariant subspaces. Its selection-only part recovers the one-to-one result of Rowe, Vose and Wright (2005a) and the uniform-tie case of Good, Parker, Puljiz and Rowe (2016). The argument needs only an invertible mutation matrix, so it also covers $q$-ary strings and the complement map (Section~\ref{sec:other}).

Three consequences follow. First, any compatible genotype partition that isolates the optimum needs at least $n + 1$ blocks, and this bound is met exactly on sphere-block landscapes, of which there are $\binom{n}{1}!\,\binom{n}{2}! \cdots \binom{n}{n}!$ classes among one-to-one landscapes. Second, the size of the exact model and the difficulty of the landscape are separate properties: all one-to-one sphere-block landscapes share one partition and mutation quotient, and at three bits this family contains both the fastest landscape classes (Hamming sphere encodings) and the slowest (traps) for the (1+1)~EA and the tournament GA. Within the sphere-block family the monotone order is the fastest and the reverse order the slowest for both algorithms at every $n$ up to 8 and every tested mutation rate below $1/2$ (Table~\ref{tab:extremes}). Beyond the (1+1)~EA, for which the Hamming sphere encodings are known to be easiest for mutation rates below one half (Wilson, 2026), we do not prove this for general $n$. Third, the quotient graphs built from search-neutral sets are the corresponding object for proportional selection, where blocks must have constant fitness instead of level-contiguous fitness.

Both characterizations were checked without exception at three bits: Theorem~\ref{thm:main} on all 3,477,600 pairs of landscape class and partition, and Theorem~\ref{thm:ties} on all 49,642,740. The main open step is crossover.

\section*{Code availability}

All computations can be reproduced with the Python scripts included as ancillary files with this arXiv submission. The included README maps every table and numerical claim to a script and to the output of a clean run. An archived release with a permanent DOI will follow.

\section*{References}
\begin{list}{}{\setlength{\leftmargin}{1.5em}\setlength{\itemindent}{-1.5em}\setlength{\itemsep}{3pt}\setlength{\parsep}{0pt}}
\small
\item Boyd, S., Diaconis, P., Parrilo, P., and Xiao, L. (2005). Symmetry analysis of reversible Markov chains. \emph{Internet Mathematics}, 2(1), 31--71.
\item Buchholz, P. (1994). Exact and ordinary lumpability in finite Markov chains. \emph{Journal of Applied Probability}, 31(1), 59--75.
\item Chicano, F., Sutton, A.~M., Whitley, L.~D., and Alba, E. (2015). Fitness probability distribution of bit-flip mutation. \emph{Evolutionary Computation}, 23(2), 217--248.
\item Doerr, B., Johannsen, D., and Winzen, C. (2012). Multiplicative drift analysis. \emph{Algorithmica}, 64(4), 673--697.
\item Doerr, B., and K\"otzing, T. (2024). Lower bounds from fitness levels made easy. \emph{Algorithmica}, 86, 367--395.
\item Doerr, B., and Winzen, C. (2014). Ranking-based black-box complexity. \emph{Algorithmica}, 68(3), 571--609.
\item Fon-Der-Flaass, D.~G. (2007). Perfect 2-colorings of a hypercube. \emph{Siberian Mathematical Journal}, 48(4), 740--745.
\item Garnier, J., Kallel, L., and Schoenauer, M. (1999). Rigorous hitting times for binary mutations. \emph{Evolutionary Computation}, 7(2), 173--203.
\item Godsil, C.~D. (1993). \emph{Algebraic Combinatorics}. Chapman and Hall.
\item Good, C., Parker, D., Puljiz, M., and Rowe, J.~E. (2016). A characterisation of compatible state space aggregations for discrete dynamical systems. Unpublished manuscript, University of Birmingham.
\item He, J., Chen, T., and Yao, X. (2015). On the easiest and hardest fitness functions. \emph{IEEE Transactions on Evolutionary Computation}, 19(2), 295--305.
\item Kemeny, J.~G., and Snell, J.~L. (1960). \emph{Finite Markov Chains}. Van Nostrand.
\item Lehre, P.~K., and Witt, C. (2012). Black-box search by unbiased variation. \emph{Algorithmica}, 64(4), 623--642.
\item Liefooghe, A., and Verel, S. (2026). Inventory of the 12\,007 low-dimensional pseudo-Boolean landscapes invariant to rank, translation, and rotation. arXiv:2604.05530.
\item Mitavskiy, B., Rowe, J.~E., Wright, A.~H., and Schmitt, L.~M. (2008). Quotients of Markov chains and asymptotic properties of the stationary distribution of the Markov chain associated to an evolutionary algorithm. \emph{Genetic Programming and Evolvable Machines}, 9(2), 109--123.
\item Moey, C.~C.~J., and Rowe, J.~E. (2004). A reduced Markov model of GAs without the exact transition matrix. In \emph{Parallel Problem Solving from Nature, PPSN VIII}, LNCS 3242, pp.~72--80. Springer.
\item Nix, A.~E., and Vose, M.~D. (1992). Modeling genetic algorithms with Markov chains. \emph{Annals of Mathematics and Artificial Intelligence}, 5(1), 79--88.
\item Reidys, C.~M., and Stadler, P.~F. (2001). Neutrality in fitness landscapes. \emph{Applied Mathematics and Computation}, 117, 321--350.
\item Rowe, J.~E., Vose, M.~D., and Wright, A.~H. (2002). Group properties of crossover and mutation. \emph{Evolutionary Computation}, 10(2), 151--184.
\item Rowe, J.~E., Vose, M.~D., and Wright, A.~H. (2005a). Coarse graining selection and mutation. In \emph{Foundations of Genetic Algorithms, FOGA 2005}, LNCS 3469, pp.~176--191. Springer. \href{https://doi.org/10.1007/11513575_10}{doi:10.1007/11513575\_10}
\item Rowe, J.~E., Vose, M.~D., and Wright, A.~H. (2005b). State aggregation and population dynamics in linear systems. \emph{Artificial Life}, 11(4), 473--492. \href{https://doi.org/10.1162/106454605774270624}{doi:10.1162/106454605774270624}
\item Rowe, J.~E., Vose, M.~D., and Wright, A.~H. (2010). Representation invariant genetic operators. \emph{Evolutionary Computation}, 18(4), 635--660.
\item Shpak, M., Stadler, P.~F., Wagner, G.~P., and Hermisson, J. (2004). Aggregation of variables and system decomposition: applications to fitness landscape analysis. \emph{Theory in Biosciences}, 123(1), 33--68.
\item Spears, W.~M., and De~Jong, K.~A. (1997). Analyzing GAs using Markov models with semantically ordered and lumped states. In R.~K. Belew and M.~D. Vose (eds.), \emph{Foundations of Genetic Algorithms 4}, pp.~85--100. Morgan Kaufmann.
\item Stadler, P.~F., and Tinhofer, G. (1999). Equitable partitions, coherent algebras and random walks: applications to the correlation structure of landscapes. \emph{MATCH Communications in Mathematical and in Computer Chemistry}, 40, 215--261.
\item Stephens, C.~R., and Waelbroeck, H. (1999). Schemata evolution and building blocks. \emph{Evolutionary Computation}, 7(2), 109--124.
\item Sudholt, D. (2013). A new method for lower bounds on the running time of evolutionary algorithms. \emph{IEEE Transactions on Evolutionary Computation}, 17(3), 418--435.
\item Vose, M.~D. (1999). \emph{The Simple Genetic Algorithm: Foundations and Theory}. MIT Press.
\item Wegener, I. (2002). Methods for the analysis of evolutionary algorithms on pseudo-Boolean functions. In R.~Sarker, X.~Yao and M.~Mohammadian (eds.), \emph{Evolutionary Optimization}, pp.~349--369. Kluwer.
\item Wilson, D., and Kaur, D. (2008). Using quotient graphs to model neutrality in evolutionary search. In \emph{Proceedings of the 10th Annual Conference Companion on Genetic and Evolutionary Computation (GECCO 2008)}, pp.~2233--2238. ACM.
\item Wilson, D., and Kaur, D. (2009). Search, neutral evolution, and mapping in evolutionary computing: a case study of grammatical evolution. \emph{IEEE Transactions on Evolutionary Computation}, 13(3), 566--590. \href{https://doi.org/10.1109/TEVC.2008.2009063}{doi:10.1109/TEVC.2008.2009063}
\item Wilson, D. (2026). On monotonic Hamming sphere landscapes. \href{https://arxiv.org/abs/2611.28510}{arXiv:2611.28510} [cs.NE].
\end{list}

\end{document}